\documentclass[lettersize,journal]{IEEEtran}
\usepackage{algorithm}
\usepackage[noend]{algpseudocode}
\usepackage{amsmath,amsfonts}
\usepackage{array}
\usepackage{textcomp}
\usepackage{stfloats}
\usepackage[hyphens]{url}
\usepackage{verbatim}
\usepackage{cite}
\usepackage{amssymb}
\usepackage[noend]{algpseudocode}
\usepackage{multirow}
\usepackage[switch]{lineno}
\usepackage{color}
\usepackage{pifont}
\usepackage{graphicx}
\usepackage{xcolor}
\usepackage{subcaption}
\usepackage{xspace}
\graphicspath{{./img/}}
\newsavebox{\fitb}
\newcommand{\fitwidth}[1]{\sbox{\fitb}{#1}\ifdim\wd\fitb>\linewidth\resizebox{\linewidth}{!}{\usebox{\fitb}}\else\usebox{\fitb}\fi}
\newcommand{\eg}{\emph{e.g.}\@\xspace}

\usepackage{color}
\usepackage[hidelinks]{hyperref}

\bstctlcite{IEEEexample:BSTcontrol}
\begin{document}

\title{PLAID: Patch Gaussian Latent Discriminant Modeling  \\ for Few-Shot Biometric Image Verification}

\author{Wanglong Lu, Jikai Wang, Jingjing Zheng, Minglun Gong, Sima Rezaeipourfarsangi, Vinícius Veloso de Melo, \\ Farzaneh Shoeleh, Terrence Tricco, Hanli Zhao$^{*}$, and Xianta Jiang%
\thanks{This work was supported by the Zhejiang Provincial Natural Science Foundation of China (Grant No. LMS26F020042).}
\thanks{W. Lu, J. Wang, and H. Zhao are with the College of Computer Science and Artificial Intelligence, Wenzhou University, Wenzhou 325035, China.}%
\thanks{J. Zheng is with the Department of Mathematics, University of British Columbia,  British Columbia, V6T 1Z2, Canada.}%
\thanks{W. Lu, S. Rezaeipourfarsangi, V. Melo,  and F. Shoeleh are with the AI Analytics Team, Nasdaq, St. John's, A1A 0L9, Canada.}%
\thanks{T. Tricco, and X. Jiang are with the Department of Computer Science, Memorial University of Newfoundland, St. John's, NL A1B 3X5, Canada.}%
\thanks{M. Gong is with the School of Computer Science University of Guelph Guelph, ON, N1G 2W1, Canada.}%
\thanks{$^{*}$ Corresponding author. E-mail: hanlizhao@wzu.edu.cn}}

\maketitle

\begin{abstract}
Few-shot biometric image verification is a challenging task that requires robust feature representations and discriminative modeling to generalize effectively from limited labeled samples.
We propose PLAID, a novel Patch Gaussian Latent Discriminant Modeling method, that integrates pre-trained deep feature embeddings with Gaussian-driven discriminative subspace learning.
By leveraging patch-level latent features extracted from pre-trained neural networks (\eg, CNN, Transformer, Mamba), PLAID captures fine-grained spatial patterns and models class-specific distributions under a Gaussian assumption.
Our method employs advanced subspace alignment techniques to maximize class separability while preserving intra-class correlations.
Extensive experiments validate the effectiveness of PLAID, achieving the highest average AUROC over 8 few-shot biometric verification benchmarks, 4.6 percentage points above the best baseline, and extending its applicability to 17 widely used neural networks.
Moreover, PLAID remains effective when only forgeries of other identities are available as negative samples, and against random impostors, it obtains a higher average AUROC and a lower average EER than all compared methods. The code is available at \url{https://github.com/LonglongaaaGo/PLAID}.
\end{abstract}


\section{Introduction}\label{sec:intro}
\IEEEPARstart{B}{iometric} image verification refers to the task of determining whether a given image belongs to a claimed identity or category.
It plays a critical role in various applications such as identity verification~\cite{TIFS_2022_He,TIFS_Face_2007}, visual inspection~\cite{TIFS_2013_Mahdian,TIFS_2017_Qin}, and image authenticity assessment~\cite{TIFS_2024_Xu}. In the context of information security, these traits form the foundation of secure verification systems, play a critical role in preventing unauthorized access and thwarting presentation attacks (\eg, spoofing)~\cite{liu2022fingerprint}. These tasks often require distinguishing between subtle visual differences while being robust to variations such as pressure, stroke dynamics, and sensor noise.

In real-world biometric systems, verification processes are frequently followed by manual review of anomalous or uncertain cases~\cite{Deng_2026}.
These edge cases are typically collected and labeled by human experts in order to improve system reliability.
Such annotated anomaly data present a valuable yet underexplored opportunity: how can we effectively leverage a small number of labeled forgery samples to enhance verification performance?
This practical need gives rise to the few-shot image verification setting, where only a limited number of labeled samples are available per identity.
In such scenarios, learning robust and discriminative feature representations becomes especially challenging.
While existing deep learning methods often rely on large-scale annotated datasets, simpler statistical approaches may lack the capacity to model the complex patterns found in high-dimensional biometric data.

In this context, pre-trained deep neural networks, such as CNN~\cite{lecun2002gradient}, Transformer~\cite{vaswani_attention_2017}, and Mamba~\cite{gu2024mamba}, have demonstrated remarkable success in generating semantically rich feature embeddings.
These embeddings, often referred to as latent feature spaces, encode high-level abstractions of input data, making them ideal for downstream tasks, such as image recognition or verification.
For instance, CLIP’s linear probe approach~\cite{CLIP} showcases the power of pre-trained embeddings with limited training data, demonstrating that even simple linear classifiers can achieve competitive results across various tasks.
However, such approaches primarily operate on global embeddings, which limits their effectiveness in handling fine-grained patterns critical for tasks such as forgery identification.

Given their potential for modeling deviations from normal patterns, anomaly detection methods offer a promising solution for few-shot biometric verification scenarios.
Some anomaly detection methods, such as those employing Bayesian prompt learning~\cite{Qu_2025_CVPR}, state space modeling~\cite{he2024mambaad}, and feature inversion~\cite{InvAD}, have been proposed to learn normal feature representations for identifying abnormal visual patterns.
These approaches achieve over $90\%$ AUROC on controlled industrial benchmarks by mapping uncorrupted samples into a compact feature manifold~\cite{bergmann2019mvtec}.
However, in biometric image verification, the data often exhibit high intra-class variability.
In systems with hundreds or even thousands of enrolled users, these methods (\eg, MambaAD~\cite{he2024mambaad} and InvAD~\cite{InvAD}) struggle due to their limited capacity to model such a diverse user base.
Furthermore, as users are continuously added or updated in real-world systems, an incremental anomaly detection strategy becomes necessary to ensure scalability and adaptability.

There are two main challenges for biometric image verification: the first is the need for fine-grained modeling. For this challenge, patch-based inference provides a promising alternative by focusing on localized regions of an image rather than relying solely on global features.
Each patch captures valuable spatial information that can reveal subtle inconsistencies or localized anomalies, which are crucial for fine-grained classification and anomaly detection. Studies~\cite{dosovitskiy2021an,vim2024zhu,sub_image} have shown that leveraging patch-level analysis can effectively capture both structural and semantic information within an image, offering a finer granularity for verification tasks. The second challenge is scalable, few-shot identity modeling. With high intra-class variability and only a handful of samples per user, the system must build reliable per-identity distributions while staying efficient as enrollment grows. For this challenge, combining patch-based inference~\cite{Modeling_patch} with statistical modeling, such as Gaussian-based approaches~\cite{padim}, further enhances its effectiveness.
By modeling the feature distribution of each identity, the system can achieve efficient and scalable verification.
Gaussian modeling is particularly well-suited for few-shot scenarios, as it can estimate class-specific distributions from limited samples, while maintaining low computational cost.

To this end, we propose PLAID, a novel Patch Gaussian Latent Discriminant Modeling method, that unifies patch-level feature extraction with statistical discriminative modeling. PLAID operates by extracting localized patch embeddings from pre-trained deep neural networks and modeling their distributions using multivariate Gaussians. By leveraging the representational power of pre-trained networks and combining it with Gaussian-driven subspace learning~\cite{Zhao2024}, PLAID optimally aligns class distributions within the latent feature space.
This approach leverages statistical principles to improve inter-class separability while maintaining intra-class consistency, enabling robust few-shot image verification without additional training or fine-tuning of pre-trained models. Unlike traditional Linear Discriminant Analysis (LDA) that operates on flattened, global features, our approach applies Gaussian-driven subspace learning at the patch level within the deep feature space. Furthermore, compared to existing patch-based methods (\eg, PaDiM) that solely model the normal distribution, PLAID uniquely captures and separates both genuine and forged distributions for precise biometric verification.

The main contributions of this work are as follows:
\begin{itemize}
\item We propose PLAID, a method that combines pre-trained deep features with Gaussian-driven discriminative modeling. By leveraging localized patch features, PLAID captures subtle spatial patterns crucial for image verification in few-shot scenarios.

\item PLAID employs discriminative subspace learning under Gaussian assumptions, aligning class distributions and improving separation while ensuring computational efficiency. For example, it only requires 2.07 seconds and 0.09M parameters (using ResNet-18~\cite{He_2016_CVPR}) per identity modeling.

\item Extensive experiments on 8 benchmarks across 17 widely used networks (\eg, CNNs~\cite{lecun2002gradient}, Transformers~\cite{vaswani_attention_2017}, Mambas~\cite{gu2024mamba}) demonstrate that PLAID achieves state-of-the-art performance, highlighting its effectiveness and generalizability. PLAID also remains effective when only forgeries of other identities are available.
\end{itemize}

\section{Related work}
\label{sec:related_work}

\begin{figure}[!t]%
    \centering
    \includegraphics[width=0.485\textwidth]{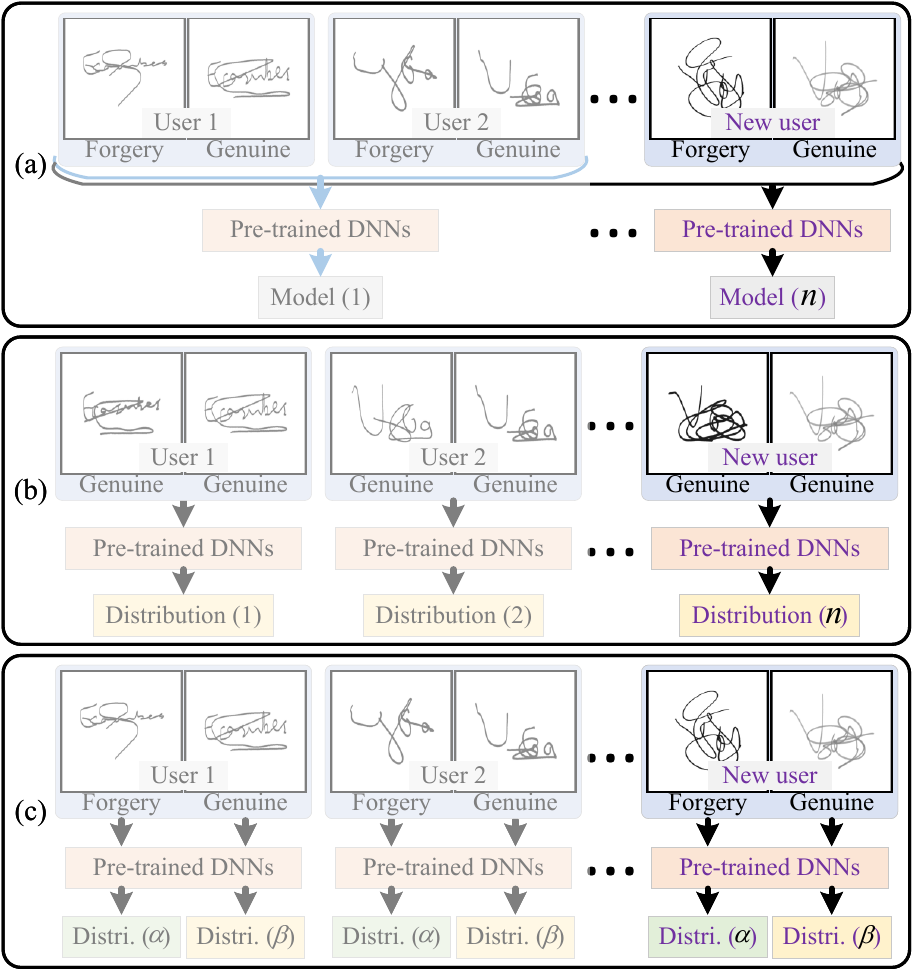}
    \caption{
    Comparison of existing paradigms (a, b)  and our proposed PLAID (c) in a few-shot incremental verification setting, where a new identity (with purple color) is added to the system: (a) Image recognition methods are trained across many users but must be updated when new users are introduced, limiting scalability.
     (b) Existing anomaly detection methods can build normal distributions per user but neglect informative negative samples. Our PLAID method (c) directly models both forgery and genuine distributions using few-shot support sets.
     It is efficient and can be generalized to unseen users with minimal supervision.
    }
    \label{fig:fig_diff_pipeline}
\end{figure}

As illustrated in Fig.~\ref{fig:fig_diff_pipeline}, in image verification scenarios, users explicitly provide their identity (\eg, an ID number), and the system verifies whether the input matches the claimed identity~\cite{taigman2014deepface}. To ensure accurate verification, the recognition model must be updated whenever new users are added. To handle this challenge, existing approaches can be broadly categorized into two paradigms: image recognition (Fig.~\ref{fig:fig_diff_pipeline} (a)) and anomaly detection-based methods (Fig.~\ref{fig:fig_diff_pipeline} (b)).

\textbf{Image recognition.}
As shown in Fig.~\ref{fig:fig_diff_pipeline} (a), image recognition involves training a separate model for a set of users.
Traditional shallow machine learning algorithms such as Support Vector Machines (SVM), using handcrafted low-level or shallow visual features~\cite{Zhao2018,Dalal_HOG,lowe2004_SHIFT,bay2006surf} have been studied extensively for image recognition tasks. However, shallow visual features are susceptible to variations in imaging conditions, and thus have limited robustness and generalization capabilities.

By extracting multi-level features automatically, deep neural networks (DNNs), such as CNN~\cite{Simonyan2014,He_2016_CVPR,lecun2002gradient}, Transformer~\cite{vaswani_attention_2017}, and Mamba~\cite{gu2024mamba}, have established dominant benchmarks (often surpassing 80\% accuracy) on large-scale image recognition datasets~\cite{Lu2021,zhao2022probability}.
To enhance robustness and interpretability, researchers have explored integrating DNNs with classical statistical methods such as SVM~\cite{lee2024deep}, Discriminant Analysis~\cite{Discriminant_Analysis_DNN,dorfer2015deep,Hu_2019_TIP} (\eg, Probabilistic LDA~\cite{prince2007probabilistic}), Fisher Vector encoding~\cite{Fisher_vector_encoding}, and Quadratic Discriminant Analysis~\cite{khawand2023continual}.
Prior work on metric-learning losses, such as large-margin softmax~\cite{liu2016large}, further motivates enforcing strict inter-class separation in embedding space.
While these methods have achieved notable success, directly applying them to image verification tasks may lack the flexibility needed to effectively accommodate new users.

Several studies demonstrated that a simple transfer learning baseline (i.e., learning a supervised model using the training set and adapting it using a simple adaptation algorithm, such as logistic regression) performs better than all meta-learning methods~\cite{rizve2021exploring}.
Simultaneously, large-scale vision-language models~\cite{CLIP,Pham_2021,zhang2022contrastive,Singh_2022_CVPR} leverage cross-modal contrastive pretraining to encode highly generic visual representations, facilitating robust zero-shot generalization capabilities across diverse downstream verification tasks.
For example, models pre-trained on large datasets are fine-tuned on smaller-scale data, such as fitting a linear {CLIP classifier (linear-probe)~\cite{CLIP}}.
To transfer pre-trained knowledge to downstream tasks, prompt tuning {with context optimization (CoOp)}~\cite{zhou2022coop} is a popular parameter-efficient method, which optimizes the prompts using a small number of annotated images of each category.  Several prompt-tuning-based variations are further proposed for  better generalization~\cite{zhou2022conditional}, avoiding overfitting~\cite{Zhu_2023_ICCV}, optimizing test-time prompts~\cite{shu2022testtime}, and multi-label recognition~\cite{sun2022dualcoop}, few-shot adaptation~\cite{wang2024teg}.
However, when new users are included, they have to re-train or fine-tune for each user, resulting in high computational cost and memory usage.

\textbf{Anomaly detection and verification.}
As depicted in Fig.~\ref{fig:fig_diff_pipeline} (b), image verification tasks involve assessing the authenticity of images, often employing standard anomaly detection techniques alongside various image verification methods.
Anomaly detection (AD) focuses on detecting and localizing anomalies using a small set of normal samples as a support set, particularly in industrial anomaly detection scenarios~\cite{Jae_2023}.
Few-shot anomaly detection (FSAD) presents significant challenges beyond conventional AD by requiring fine-grained defect localization rather than coarse image-level anomaly decisions~\cite{frikha2021few}.
Early FSAD methods, such as TDG~\cite{sheynin2021hierarchical} and DiffNet~\cite{rudolph2021same}, adopt a category-specific strategy. Recent developments in FSAD have moved towards category-agnostic methods to improve robustness and generalization without fine-tuning, such as RegAD~\cite{regad}.
Other approaches leverage prototype learning~\cite{gu2023prototype} or multimodal prompts~\cite{li2024promptad} to further enhance generalization~\cite{fang2027cmrc}.

Other image verification methods deal with more sophisticated changes, such as verifying patterns, styles, or semantic content within the image.
Examples include identity verification~\cite{KITTLER1997845}, iris recognition~\cite{Daugman_4305270}, fingerprint spoof detection~\cite{banerjee2020defraudnet}, and signature verification~\cite{Siamese1993}.
Biometric verification techniques, such as those based on temporal dynamics of handwriting~\cite{Jia2019mdpi,Jia2018prcv}, have shown effectiveness in online signature verification.
Several approaches~\cite{RUIZ202030,LIU2021108009} focus on static image features or incorporate multi-task learning~\cite{VIANA2023119589} and intrinsic Riemannian embedding~\cite{GIAZITZIS2025125470} to improve the feature separability between genuine and forged biometric samples.
However, these methods face significant challenges in handling forgery cases, where anomalies are often manually introduced and exhibit complex high-level differences rather than simple structural inconsistencies.

As shown in Fig.~\ref{fig:fig_diff_pipeline} (c), to address these challenges mentioned above, our method directly models the distributions of each identity using pre-trained deep neural networks, eliminating the need for frequent retraining and enhancing the scalability of image verification tasks.

\section{Methodology}

We propose PLAID to address few-shot biometric image verification.
By leveraging the representational power of pre-trained DNNs (\eg, CNN~\cite{lecun2002gradient}, Transformer~\cite{vaswani_attention_2017}, and Mamba~\cite{gu2024mamba}) and drawing inspiration from well-established statistical principles for optimal class separation~\cite{Zhao2024}, our approach {applies} these concepts to patches in the deep feature space, enabling robust class separability and precise image verification within localized regions of an image.

\begin{figure*}[!t]%
    \centering
    \includegraphics[width=1\textwidth]{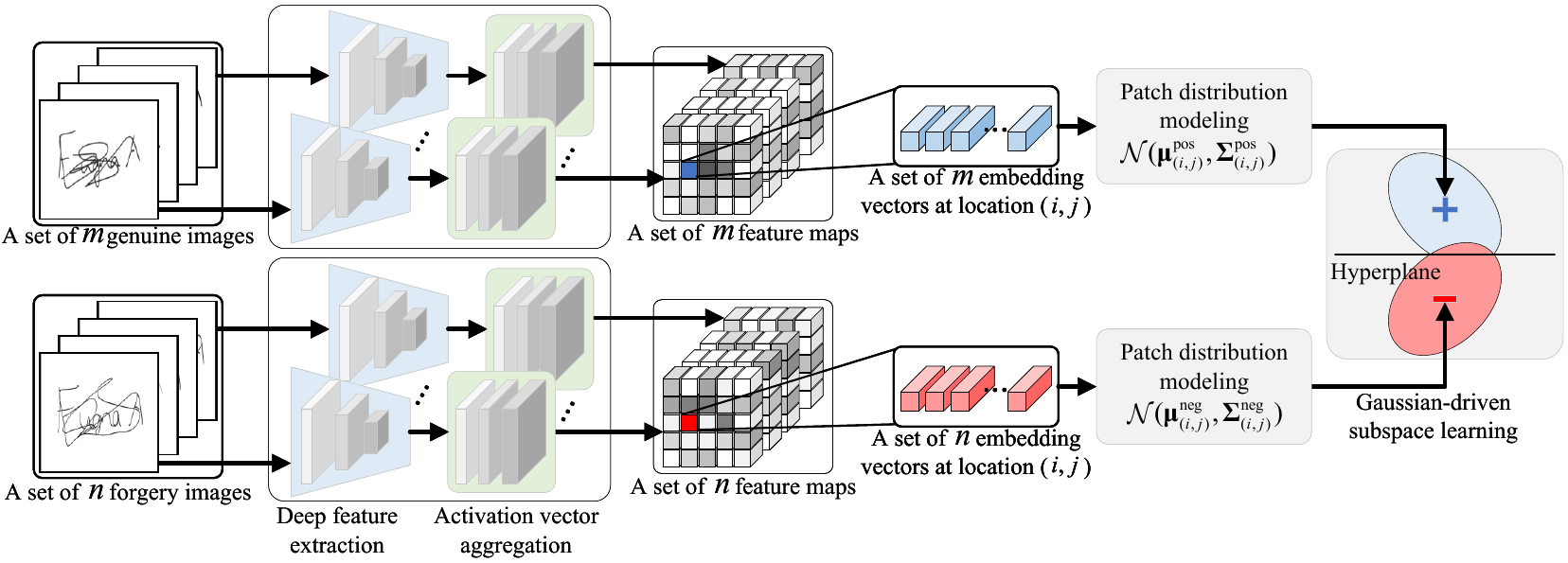}
    \caption{
    The overall pipeline of PLAID modeling. PLAID extracts multi-level patch features from both positive and negative support sets. Each image patch is mapped to its corresponding location $(i,j)$ in the feature space. At each position, the associated embeddings (activation vectors) are aggregated to construct patch-based multivariate Gaussian models. The Gaussian-driven subspace learning then maximizes inter-class separability while minimizing intra-class variance, ensuring robust and discriminative feature representation.
    }
    \label{fig:fig_framework}
\end{figure*}

As shown in Fig.~\ref{fig:fig_framework}, given forgery and genuine support sets for an identity, our PLAID modeling extracts {their} feature representations using a pre-trained encoder. PLAID then aggregates multi-scale feature maps to obtain a unified representation.
For each spatial position $(i, j)$ in the feature maps, PLAID models the patch-based feature distributions for the forgery and genuine classes as multivariate Gaussian distributions.
Our Gaussian-driven subspace learning {constructs} a hyperplane for each position based on the modeled distributions.
These hyperplanes are then {used to verify} a new incoming image, enabling verification at a patch level.

\textbf{Notations and conventions.}
Unless otherwise specified, we use $ a $, $ \boldsymbol{a}$, $\mathbf{A}$, and $\mathcal{A}$ to denote scalars, vectors, tensors, and sets of tensors, respectively.
We use $\mathbf{A}_{[i,j]}$ to represent the $(i,j)$-th vector in the tensor $\mathbf{A}$.
We denote $\mathbf{A}_{i}$ or $\mathbf{A}_{(i,j)}$ as the tensor ($\boldsymbol{a}_{i}$ or $\boldsymbol{a}_{(i,j)}$ as the vector) corresponding to index $i$ or to the spatial location $(i,j)$, respectively.
We define $E(\cdot)$ as a feature extractor and $\mathcal{A}(\cdot)$ as a function.

\subsection{Deep feature extraction}
Pre-trained deep neural networks are widely recognized for their ability to extract rich, semantically meaningful embeddings from input data. In our method, a pre-trained model {serves} to extract patch-level embeddings, capturing both fine-grained and global contextual information.

For an identity, given a forgery support set $\mathcal{S}^{\text{neg}} = \{\hat{\mathbf{I}}_1, \hat{\mathbf{I}}_2, \ldots, \hat{\mathbf{I}}_n\}$ and a genuine support set $\mathcal{S}^{\text{pos}} = \{\mathbf{I}_1, \mathbf{I}_2, \ldots, \mathbf{I}_m\}$, each containing $n$ and $m$ images, we extract {their} corresponding feature representations using a pre-trained encoder ${E}(\cdot)$. The extracted features for the forgery and genuine support sets are {then expressed} as:
\begin{equation}\label{equ:feature_encode}
    \begin{aligned}
        \mathcal{T}^{\text{neg}} = \mathcal{E}(\mathcal{S}^{\text{neg}})  :=  \{E({\hat{\mathbf{I}}_1}),E({\hat{\mathbf{I}}_2}), \ldots,E({\hat{\mathbf{I}}_n})\}, \\
        \mathcal{T}^{\text{pos}} = \mathcal{E}(\mathcal{S}^{\text{pos}})  :=  \{E({\mathbf{I}_1}),E({\mathbf{I}_2}), \ldots,E({\mathbf{I}_m})\},
    \end{aligned}
\end{equation}
where the encoder produces a set of feature maps $\mathcal{F} = E(\mathbf{I})$ for each input image ${\mathbf{I}} \in \mathbb{R}^{h \times w \times 3}$ (${\mathbf{I}} \in \mathcal{S}^{\text{neg}}$ or ${\mathbf{I}} \in \mathcal{S}^{\text{pos}}$); $\mathcal{F} = \{\mathbf{F}_i \in \mathbb{R}^{\hat{h}_{i} \times \hat{w}_{i} \times \hat{c}_{i}} \mid i \in [1, l]\}$ ({ranging} from shallow-level to deep-level features).
$\hat{h}_{i}$, $\hat{w}_{i}$, and $\hat{c}_{i}$ correspond to the {height}, width, and channel number for each feature map $\mathbf{F}_i$, {while $l$ represents the number of feature maps}.
These feature maps encode hierarchical information across multiple layers, serving as the foundation for subsequent modeling.

\subsection{Activation vector aggregation}
To construct a comprehensive representation, spatially corresponding activation vectors from multiple feature maps are concatenated, {aggregating multi-level semantic information and} enabling the model to capture both local and global patterns.
Each patch in the input image corresponds to a spatially aligned embedding vector derived from these stages.
We aggregate multi-scale feature maps to obtain {the final} representations:
\begin{equation}\label{equ:feature_concat}
    \begin{aligned}
    \mathcal{X}^{\text{neg}} = \mathcal{C}(\mathcal{T}^{\text{neg}}) :=  [\hat{\mathbf{X}}_1,\hat{\mathbf{X}}_2, \ldots,\hat{\mathbf{X}}_n], \\
    \mathcal{X}^{\text{pos}} = \mathcal{C}(\mathcal{T}^{\text{pos}}) :=  [\mathbf{X}_1,\mathbf{X}_2, \ldots,\mathbf{X}_m],
    \end{aligned}
\end{equation}
where $\mathcal{C}(\cdot)$ denotes the operation of concatenating and aligning feature maps across different spatial resolutions. Each aggregated feature map $\mathbf{X} \in \mathbb{R}^{u \times v \times c}$ ($\mathbf{X} \in \mathcal{X}^{\text{pos}}$ or $\mathbf{X} \in \mathcal{X}^{\text{neg}}$) is obtained as:
\begin{equation}
\mathbf{X} = \mathcal{A}(\mathcal{F})  := [\mathbf{F}_1,\mathcal{UP}(\mathbf{F}_2),\ldots,\mathcal{UP}(\mathbf{F}_l)],
\end{equation}
where $u$ and $v$ denote the spatial dimensions, and $c$ is the total number of channels after concatenation, {defined as} $u=\hat{h}_{1}$, $v=\hat{w}_{1}$, $c=\sum_{i=1}^l \hat{c}_{i}$.  $\hat{c}_{i}$ indicates the channel number of the $i$-th feature map.
$\mathcal{A}(\cdot)$ {represents} the aggregation function for a given feature map set $\mathcal{F}$, {while $[\cdot]$ denotes the} concatenation operation; $\mathcal{UP}(\cdot)$ is an upsample operation {used to align all feature map to} the same spatial dimension $u \times v$.
To ensure consistency, we upsample all feature maps to align with the highest-resolution feature map, resulting in an aggregated tensor.
This aggregated representation encodes multi-scale information, forming the basis for patch-level modeling.

\subsection{Patch distribution modeling}
For each spatial position $(i, j) \in [1, u] \times [1, v]$ in the feature maps, we model the patch-based feature distributions for the forgery and genuine classes as multivariate Gaussian distributions:
\begin{equation}\label{equ:feature_modling}
    \begin{aligned}
    \mathcal{N}(\boldsymbol{\mu}^\text{neg}_{(i,j)}, \boldsymbol{\Sigma}^\text{neg}_{(i,j)}) := \mathcal{M}(\mathcal{X}^\text{neg}_{(i,j)}), \\
    \mathcal{N}(\boldsymbol{\mu}^\text{pos}_{(i,j)}, \boldsymbol{\Sigma}^\text{pos}_{(i,j)}) := \mathcal{M}(\mathcal{X}^\text{pos}_{(i,j)}),
    \end{aligned}
\end{equation}
where $\mathcal{X}^\text{neg}_{(i,j)}$ and $\mathcal{X}^\text{pos}_{(i,j)}$ represent the sets of patch embeddings at position $(i, j)$ for the forgery and genuine sets, respectively, and $\mathcal{M}(\cdot)$ is the modeling function that estimates the mean vector $\boldsymbol{\mu}_{(i,j)}$ ($\boldsymbol{\mu}^\text{neg}_{(i,j)}$ or $\boldsymbol{\mu}^\text{pos}_{(i,j)}$) and covariance matrix $\boldsymbol{\Sigma}_{(i,j)}$ ($\boldsymbol{\Sigma}^\text{neg}_{(i,j)}$ or $\boldsymbol{\Sigma}^\text{pos}_{(i,j)}$) for the Gaussian distribution.

For a given aggregated feature set $\mathcal{X}$ ($\mathcal{X}^{\text{neg}}$ or $\mathcal{X}^{\text{pos}}$), the embedding vectors for a specific patch position are aggregated into a set:
\[\{\mathbf{X}_{k[i,j]} \mid k \in [1, a]\},\]
where $\mathbf{X}_{k[i,j]} \in \mathbb{R}^{c \times 1}$ represents the embedding vector for position $(i, j)$ in the $k$-th image. $a$ could be $n$ for forgery and $m$ for genuine sets, respectively.
Under the Gaussian assumption, the distribution of these embeddings is modeled as $\mathcal{N}(\boldsymbol{\mu}_{(i,j)}, \boldsymbol{\Sigma}_{(i,j)})$, with the mean vector $\boldsymbol{\mu}_{(i,j)}\in \mathbb{R}^{c \times 1}$ and covariance matrix $\boldsymbol{\Sigma}_{(i,j)}\in \mathbb{R}^{c \times c}$ defined as:
\begin{equation}
\boldsymbol{\mu}_{(i,j)} = \frac{1}{a} \sum_{k=1}^a \mathbf{X}_{k[i,j]},
\end{equation}
\begin{equation}\label{equ:cov}
\boldsymbol{\Sigma}_{(i,j)} = \frac{1}{a-1} \sum_{k=1}^a (\mathbf{X}_{k[i,j]} - \boldsymbol{\mu}_{(i,j)})(\mathbf{X}_{k[i,j]} - \boldsymbol{\mu}_{(i,j)})^{\top} + \epsilon\mathbf{I}.
\end{equation}
Here, $\mathbf{I}$ is an identity matrix, and $\epsilon=0.01$ is a regularization weight ensuring numerical stability.

\subsection{Gaussian-driven subspace learning}

To enhance class separability, we project embedding vectors into a subspace where the distinction between forgery and genuine classes is maximized while maintaining minimal intra-class variability. The embedding vectors for the two classes are  modeled as multivariate Gaussian distributions:
\[
\mathcal{N}(\boldsymbol{\mu}^{\text{neg}}_{(i,j)}, \boldsymbol{\Sigma}^{\text{neg}}_{(i,j)}) \quad \text{and} \quad \mathcal{N}(\boldsymbol{\mu}^{\text{pos}}_{(i,j)}, \boldsymbol{\Sigma}^{\text{pos}}_{(i,j)}),
\]
where $\boldsymbol{\mu}^{\text{neg}}_{(i,j)}$ and $\boldsymbol{\mu}^{\text{pos}}_{(i,j)}$ represent the class means, and $\boldsymbol{\Sigma}^{\text{neg}}_{(i,j)}$ and $\boldsymbol{\Sigma}^{\text{pos}}_{(i,j)}$ capture intra-class variability.

The objective is to determine an optimal projection direction $\boldsymbol{w}_{(i,j)}$ that maximizes the separation between these two Gaussian distributions in the projected space. This involves balancing two key factors:
\begin{itemize}
    \item \textbf{Between-class variance}: The distance between class means, quantified as $\|\boldsymbol{\mu}^{\text{neg}}_{(i,j)} - \boldsymbol{\mu}^{\text{pos}}_{(i,j)}\|^2$.
    \item \textbf{Within-class variance}: The spread of data within each class, represented by the combined covariance matrix:    \begin{equation}\label{equ:winthin_class_variance}
    \begin{aligned}
    \hat{\boldsymbol{\Sigma}} = (1-\lambda) \frac{\boldsymbol{\Sigma}^{\text{neg}}_{(i,j)} +
 \boldsymbol{\Sigma}^{\text{pos}}_{(i,j)}}{2} + \lambda \mathbf{I}.
    \end{aligned}
\end{equation}
\end{itemize}
where $ \lambda =0.00001$ is a regularization hyperparameter. We utilized regularization to ensure that the projection remains robust under both few-shot and class-imbalanced conditions.
The projection direction is derived by solving an optimization problem that maximizes the ratio of between-class variance to within-class variance:
\begin{equation}\label{equ:objective}
    \begin{aligned}
    \boldsymbol{w}_{(i,j)}^{*} = \arg\max_{\boldsymbol{w}_{(i,j)}}J(\boldsymbol{w}_{(i,j)}) := \frac{\left(\boldsymbol{w}_{(i,j)}^{\top} (\boldsymbol{\mu}^{\text{neg}}_{(i,j)} - \boldsymbol{\mu}^{\text{pos}}_{(i,j)})\right)^2}{\boldsymbol{w}_{(i,j)}^{\top} \hat{\boldsymbol{\Sigma}} \boldsymbol{w}_{(i,j)}}.
    \end{aligned}
\end{equation}
This formulation shares conceptual similarities with classical techniques such as Linear Discriminant Analysis (LDA)~\cite{Zhao2024}, which also seeks optimal subspace projections under Gaussian assumptions. However, while LDA {is traditionally applied to} shallow-level features, our approach extends this principle to the patch level within the latent feature space, leveraging pre-trained deep embeddings to capture fine-grained patterns.
The optimal projection vector is given by:
\begin{equation}\label{equ:w_weight}
    \begin{aligned}
    \boldsymbol{w}_{(i,j)}^{*} = \hat{\boldsymbol{\Sigma}}^{-1} (\boldsymbol{\mu}^{\text{neg}}_{(i,j)} - \boldsymbol{\mu}^{\text{pos}}_{(i,j)}).
    \end{aligned}
\end{equation}
To construct a discriminant function, we incorporate a bias term $b^{*}_{(i,j)}\in \mathbb{R}^{1}$, which centers the decision boundary between the two distributions. This term is derived from the Bayes-optimal decision rule  assuming equal class priors and shared covariance:
\begin{equation}\label{equ:b_weight}
    \begin{aligned}
    b^{*}_{(i,j)} = -\frac{1}{2} (\boldsymbol{\mu}^{\text{neg}}_{(i,j)})^{\top} \hat{\boldsymbol{\Sigma}}^{-1} \boldsymbol{\mu}^{\text{neg}}_{(i,j)} + \frac{1}{2} (\boldsymbol{\mu}^{\text{pos}}_{(i,j)})^{\top} \hat{\boldsymbol{\Sigma}}^{-1} \boldsymbol{\mu}^{\text{pos}}_{(i,j)}.
    \end{aligned}
\end{equation}

\subsection{Classification and anomaly detection}
For a given input image $\mathbf{I}$, we first extract the aggregated features $\mathbf{X} \in \mathbb{R}^{u \times v \times c}$, obtained as $\mathcal{F} = E(\mathbf{I})$, $\mathbf{X} = \mathcal{A}(\mathcal{F})$.
For each position $(i,j)$, the classification decision boundary for a given patch is represented by:
\begin{equation}\label{equ:abnormal_score}
    \begin{aligned}
    g(\mathbf{X}_{[i,j]}) = \operatorname{Sigmoid}(\boldsymbol{w}_{(i,j)}^{*\top} \mathbf{X}_{[i,j]} + b^{*}_{(i,j)}),
    \end{aligned}
\end{equation}
where $\operatorname{Sigmoid}(\cdot)$ is the Sigmoid function.
The final verification score of the entire image is the mean over all patch scores, which can be expressed as:
\begin{equation}\label{equ:classify}
    \begin{aligned}
    s = \frac{1}{uv}\sum_{i=1}^{u}\sum_{j=1}^{v} g(\mathbf{X}_{[i,j]}),
    \end{aligned}
\end{equation}
where $s$ is the image-level verification score.
If $s$ is larger than the threshold $\gamma$, the input is classified as a forgery; otherwise, it is deemed genuine.
AUROC does not require $\gamma$. For the threshold-dependent metrics in our experiments, we report the F1-score and accuracy at the per-identity threshold that maximizes the F1-score along the precision-recall curve (F1-max and ACC-max, Section~\ref{sec:metrics}).

\subsection{Implementation of PLAID}
\begin{table*}[!t]
\centering
\caption{Detailed configuration of the three hierarchical extraction stages ($l=3$) across all 17 backbones evaluated in our study. For CNN-based models (ResNet and DenseNet), Stage 1/2/3 correspond to the outputs of the first three major encoder stages. For Transformer-based (ViT) and SSM-based (ViM) models with $L$ blocks, we extract embeddings at blocks $\lfloor L/3 \rfloor$, $\lfloor 2L/3 \rfloor$, and $L$. $\hat{c}_i$ denotes channel dimension of the $i$-th stage; $c$ is the channel count after concatenation.}
\label{tab:backbone_multistage_configs}
\footnotesize\setlength{\tabcolsep}{3pt}
\fitwidth{$
\begin{tabular}{|l|c|c|c|c|c|}
\hline
{Backbone Model} & {{Stage 1} (Low-level)} & {{Stage 2} (Mid-level)} & {{Stage 3} (High-level)} & {Dim.\ $c$} & {Feature resolution} \\
\hline
ResNet-18~\cite{He_2016_CVPR}        & Stage 1 ($\hat{c}_1 = $64)   & Stage 2 ($\hat{c}_2 = $128)  & Stage 3 ($\hat{c}_3 = $256)  & 28 & $56{\times}56 \to 14{\times}14$ \\
ResNet-34~\cite{He_2016_CVPR}        & Stage 1 ($\hat{c}_1 = $64)   & Stage 2 ($\hat{c}_2 = $128)  & Stage 3 ($\hat{c}_3 = $256)  & 28 & $56{\times}56 \to 14{\times}14$ \\
ResNet-50~\cite{He_2016_CVPR}        & Stage 1 ($\hat{c}_1 = $256)  & Stage 2 ($\hat{c}_2 = $512)  & Stage 3 ($\hat{c}_3 = $1024) & 112 & $56{\times}56 \to 14{\times}14$ \\
ResNet-101~\cite{He_2016_CVPR}       & Stage 1 ($\hat{c}_1 = $256)  & Stage 2 ($\hat{c}_2 = $512)  & Stage 3 ($\hat{c}_3 = $1024) & 112 & $56{\times}56 \to 14{\times}14$ \\
ResNet-152~\cite{He_2016_CVPR}       & Stage 1 ($\hat{c}_1 = $256)  & Stage 2 ($\hat{c}_2 = $512)  & Stage 3 ($\hat{c}_3 = $1024) & 112 & $56{\times}56 \to 14{\times}14$ \\
\hline
DenseNet-121~\cite{huang2017densely}     & Block 1 ($\hat{c}_1 = $256)  & Block 2 ($\hat{c}_2 = $512)  & Block 3 ($\hat{c}_3 = $1024) & 112 & $56{\times}56 \to 14{\times}14$ \\
DenseNet-161~\cite{huang2017densely}     & Block 1 ($\hat{c}_1 = $384)  & Block 2 ($\hat{c}_2 = $768)  & Block 3 ($\hat{c}_3 = $2112) & 204 & $56{\times}56 \to 14{\times}14$ \\
\hline
ConvNeXt-tiny~\cite{liu2022convnet}  & Stage 1 ($\hat{c}_1 = $96)   & Stage 2 ($\hat{c}_2 = $96)  & Stage 3 ($\hat{c}_3 = $192)  & 384   & $56{\times}56 \to 28{\times}28$ \\
ConvNeXt-small~\cite{liu2022convnet} & Stage 1 ($\hat{c}_1 = $96)   & Stage 2 ($\hat{c}_2 = $96)  & Stage 3 ($\hat{c}_3 = $192)  & 384   & $56{\times}56 \to 28{\times}28$ \\
ConvNeXt-base~\cite{liu2022convnet}  & Stage 1 ($\hat{c}_1 = $128)  & Stage 2 ($\hat{c}_2 = $128)  & Stage 3 ($\hat{c}_3 = $256)  & 512   & $56{\times}56 \to 28{\times}28$ \\
\hline
ViT-base~\cite{dosovitskiy2021an}         & Block 4 ($\hat{c}_1 = $768)  & Block 8 ($\hat{c}_2 = $768)  & Block 12 ($\hat{c}_3 = $768) & 144 & $14{\times}14$ \\
ViT-large~\cite{dosovitskiy2021an}        & Block 8 ($\hat{c}_1 = $1024) & Block 16 ($\hat{c}_2 = $1024)& Block 24 ($\hat{c}_3 = $1024)& 192 & $14{\times}14$ \\
ViT-huge~\cite{dosovitskiy2021an}         & Block 10 ($\hat{c}_1 = $1280)& Block 21 ($\hat{c}_2 = $1280)& Block 32 ($\hat{c}_3 = $1280)& 240 & $16{\times}16$ \\
DINOv2 ViT-L/14~\cite{oquab2024dinov2} & Block 8 ($\hat{c}_1 = $1024) & Block 16 ($\hat{c}_2 = $1024) & Block 24 ($\hat{c}_3 = $1024) & 192 & $16{\times}16$ \\
\hline
ViM-tiny~\cite{vim2024zhu}         & Block 8 ($\hat{c}_1 = $192)  & Block 16 ($\hat{c}_2 = $192) & Block 24 ($\hat{c}_3 = $192) & 36 & $14{\times}14$ \\
ViM-small~\cite{vim2024zhu}        & Block 8 ($\hat{c}_1 = $384)  & Block 16 ($\hat{c}_2 = $384) & Block 24 ($\hat{c}_3 = $384) & 72 & $14{\times}14$ \\
ViM-base~\cite{vim2024zhu}         & Block 8 ($\hat{c}_1 = $768)  & Block 16 ($\hat{c}_2 = $768) & Block 24 ($\hat{c}_3 = $768) & 144 & $14{\times}14$ \\
\hline
\end{tabular}
$}
\end{table*}

For feature extraction, we utilize pre-trained models from the PyTorch torchvision library, PyTorch Hub, and Hugging Face without any fine-tuning.
To exploit multi-scale structural information, PLAID extracts features from three distinct hierarchical extraction stages ($l=3$) within each backbone model.
The specific intermediate layer indices and dimensions for all 17 evaluated backbones are summarized in Table~\ref{tab:backbone_multistage_configs}. For ConvNeXt, Stage 1/2/3 are the outputs of the stem, the first stage, and the following downsampling layer. Input images are resized to $224 \times 224$ and converted to tensors with pixel values normalized to $[0, 1]$. The dense activation maps from the intermediate layers are extracted and upsampled to a consistent spatial resolution using nearest-neighbor interpolation. Random seeds were applied at three levels. The first is the random sampling of the few-shot support set from the pool of genuine samples for each test identity. The second is NumPy's random number generator, which governs stochastic operations in data pre-processing. The third is PyTorch's CPU and GPU random states, which affect non-deterministic CUDA operations. To control randomness and ensure statistical reliability, we fixed all seeds to a single integer value per experimental run. In our implementation, we report results averaged over five independently seeded runs (using seeds 111, 222, 333, 444, and 555) across all experiments.
The pseudo-codes for the PLAID modeling are shown in Algorithm~\ref{alg:plaid_modeling}.
Since our method does not require training, we did not use an optimizer or specify hyperparameters such as learning rate and batch size.
The pseudo-codes for the PLAID verification are shown in Algorithm~\ref{alg:plaid_verification}.

\begin{algorithm}[!t]
    \caption{PLAID modeling}
    \label{alg:plaid_modeling}
    \begin{algorithmic}[1]
    \Require A forgery support set $\mathcal{S}^{\text{neg}} = \{\hat{\mathbf{I}}_1, \hat{\mathbf{I}}_2, \ldots, \hat{\mathbf{I}}_n\}$, a genuine image set $\mathcal{S}^{\text{pos}} = \{\mathbf{I}_1, \mathbf{I}_2, \ldots, \mathbf{I}_m\}$, and a pre-trained encoder $E(\cdot)$

    \State \textcolor{gray}{\# Deep feature extraction}
    \State  $\mathcal{T}^{\text{neg}} =  \mathcal{E}(\mathcal{S}^{\text{neg}})$, $\mathcal{T}^{\text{pos}} = \mathcal{E}(\mathcal{S}^{\text{pos}})$
    \State \textcolor{gray}{\# Activation vector aggregation}
    \State  $
    \mathcal{X}^{\text{neg}} = \mathcal{C}(\mathcal{T}^{\text{neg}})$, $\mathcal{X}^{\text{pos}} = \mathcal{C}(\mathcal{T}^{\text{pos}})$
    \State \textcolor{gray}{\# Patch distribution modeling}
    \For{each patch position $(i, j) \in [1, u] \times [1, v]$}
        \State Get $\mathcal{N}(\boldsymbol{\mu}^\text{neg}_{(i,j)}, \boldsymbol{\Sigma}^\text{neg}_{(i,j)})$ and $\mathcal{N}(\boldsymbol{\mu}^\text{pos}_{(i,j)}, \boldsymbol{\Sigma}^\text{pos}_{(i,j)})$ (Eq.~\ref{equ:feature_modling})
        \State \textcolor{gray}{\# Gaussian-driven subspace learning}
        \State Get $\boldsymbol{w}^{*}_{(i,j)}$ and $b^{*}_{(i,j)}$ using  Eq.~\ref{equ:w_weight} and Eq.~\ref{equ:b_weight}
    \EndFor

    \State \textbf{return} $\boldsymbol{w}^{*}_{(i,j)}$ and $b^{*}_{(i,j)}$ for $(i, j) \in [1, u] \times [1, v]$
    \end{algorithmic}
\end{algorithm}

\begin{algorithm}[!t]
    \caption{PLAID verification}
    \label{alg:plaid_verification}
    \begin{algorithmic}[1]
    \Require Decision boundary $\boldsymbol{w}^{*}_{(i,j)}$ and $b^{*}_{(i,j)}$ for $(i, j) \in [1, u] \times [1, v]$, input image $\mathbf{I}$, pre-trained encoder $E(\cdot)$
    \State Extract features as $\mathcal{F} = E(\mathbf{I})$
    \State Aggregated features as $\mathbf{X} = \mathcal{A}(\mathcal{F})$
    \State \textcolor{gray}{\# Get verification score for each location}
    \For{each patch position $(i, j) \in [1, u] \times [1, v]$}
        \State Get verification score $g(\mathbf{X}_{[i,j]})$
    \EndFor
    \State \textcolor{gray}{\# Compute mean verification score across all patches}
    \State Compute $s = \frac{1}{uv}\sum_{i=1}^{u}\sum_{j=1}^{v} g(\mathbf{X}_{[i,j]})$
    \State \textbf{return} the forgery label if $s > \gamma$
    \end{algorithmic}
\end{algorithm}

\begin{figure*}[!t]%
    \centering
    \includegraphics[width=1\textwidth]{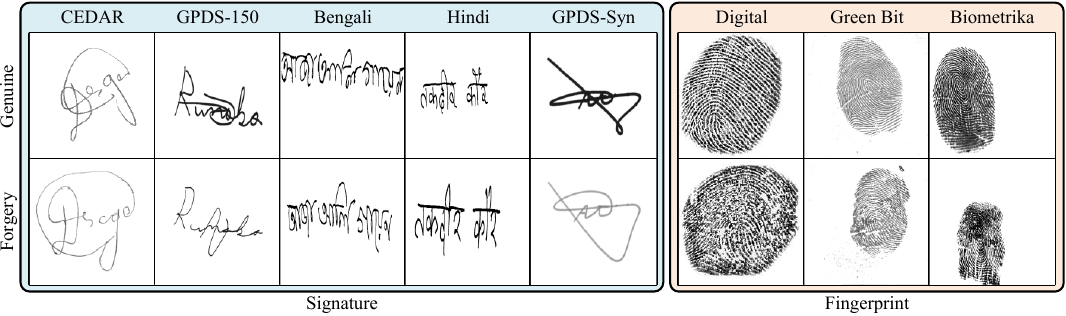}
    \caption{
    Genuine and forgery examples of five signature datasets, and three fingerprint datasets.
    }
    \label{fig:fig_dataset}
\end{figure*}

\section{Experimental setup}

\subsection{Datasets}
As shown in Fig.~\ref{fig:fig_dataset}, we evaluated the competing methods across $8$ benchmark datasets, encompassing five handwritten signature and three fingerprint verification datasets.

\textbf{Signature datasets.} The signature datasets include CEDAR~\cite{Cedar_data}, GPDS-150~\cite{GPDS_data}, Bengali, Hindi (BHSig260)~\cite{BHSig260}, and GPDS-Synthetic~\cite{GPDS_synthesis1,GPDS_synthesis2}.
Forgery signatures were imitated by practiced forgers.
We selected 150 identities from GPDS~\cite{GPDS_data} to build GPDS-150, and 1,000 identities from GPDS-Synthetic for experiments.

\textbf{Fingerprint datasets.} The fingerprint datasets are sourced from LivDet 2015~\cite{LivDet2015}, which comprises four subsets (Digital Persona, Green Bit, Biometrika, and Crossmatch), each captured using a different optical device. However, we did not utilize the Crossmatch subset, since it cannot satisfy our basic experiment setting.
Forgery fingerprints were collected using spoof materials to make artificial fingers. Moreover, we removed identities that are less than 4 images.

As detailed in Table~\ref{tab:datasets}, for each dataset, we allocated 80\% of the identities for training and the remaining 20\% for testing. The 80\% training identities are strictly used for the training or fine-tuning phases of the learning-based baseline methods (e.g., Siamese-FT, ResNet-FT, CoOp, and AnomalyVFM) to learn representations or global decision boundaries. Unless otherwise specified, PLAID, being training-free, completely bypasses this 80\% split. For few-shot baselines (e.g., Siamese-FT, RegAD, and SubspaceAD) that require reference samples during testing, we provide them with the same support sets as PLAID, drawn exclusively from the test split. For MambaAD and InvAD, we ran their official pipelines, which train a single model per dataset on genuine images only, so they use neither the per-identity support sets nor the forgery support images. For the 20\% testing identities, within each identity, we split the samples equally, with 50\% designated as the support set for reference target modeling and the other 50\% as the test set for final verification evaluations, ensuring balanced representation across categories (genuine vs. forgery). In the $k$-shot setting, $k$ genuine and $k$ forgery images are randomly drawn from the support set of each identity; if fewer than $k$ images of a class are available, all of them are used. In particular, under the 8-shot setting, each fingerprint identity has 5 genuine and 6--8 forgery support images, and each GPDS-150 identity has 8 forgery support images.
Unless otherwise specified, all the images are resized to the $224 \times 224$ resolution.

\begin{table}[!t]
	\centering
    \caption{The number of identities used for training and testing, and the number/range of images for genuine and forgery categories for each identity.  }
	\footnotesize
		\begin{tabular}{|c|cc|cc|}
			\hline
			 Dataset & \# Training & \# Test & \# Genuine & \# Forgery\\
            \hline
            CEDAR   & 44   &11   & 24  &  24 \\
            \hline
            GPDS-150   & 120    & 30 & 24  & 16 \\
            \hline
             Bengali    & 80    & 20 & 24 & 30 \\
            \hline
		Hindi   &  128   &    32  &  24 & 30 \\
            \hline
            GPDS-Synthetic  &  800   &  200    &   24 & 30  \\

            \hline
            \hline
            Digital Persona  &  104    &   26   &  10 & [12, 24] \\
            \hline
            Green Bit &  104   &    26  &    10 & [12, 24]  \\
            \hline
            Biometrika &  104   &    26  &    10 & [12, 24]  \\
            \hline

	\end{tabular}
	\label{tab:datasets}
\end{table}

\subsection{Compared methods}
We compared our method against a range of state-of-the-art (SOTA) image recognition methods. Following related studies, we conceptually categorize these baselines into: fine-tuning-based baseline models (ResNet-FT~\cite{He_2016_CVPR} and Siamese-FT~\cite{Siamese1993}), CLIP-based few-shot adaptation methods (CLIP-linear~\cite{CLIP}, CoOp~\cite{zhou2022coop}, Cross-Modal~\cite{Lin_2023_CVPR}), and anomaly-detection-based (AD) methods (PaDiM~\cite{padim}, RegAD~\cite{regad}, MambaAD~\cite{he2024mambaad}, Bayes-PFL~\cite{Qu_2025_CVPR}, InvAD~\cite{InvAD}, SubspaceAD~\cite{Lendering_2026_CVPR}, AnomalyVFM~\cite{Fucka_2026_CVPR}).

The ResNet-FT~\cite{He_2016_CVPR} model represents a basic binary classification approach, {while Siamese-FT was implemented following} the standard Siamese pipeline~\cite{Siamese1993}. For CLIP-based methods, we utilized the official repositories of CLIP-linear\footnote{\url{https://github.com/openai/CLIP}}, CoOp\footnote{\url{https://github.com/KaiyangZhou/CoOp}}, and Cross-Modal\footnote{\url{https://github.com/linzhiqiu/cross_modal_adaptation}}. For anomaly-detection-based (AD) methods, we used PaDiM\footnote{\url{https://github.com/xiahaifeng1995/PaDiM-Anomaly-Detection-Localization-master}}, RegAD\footnote{\url{https://github.com/MediaBrain-SJTU/RegAD}}, MambaAD\footnote{\url{https://github.com/lewandofskee/MambaAD}}, Bayes-PFL\footnote{\url{https://github.com/xiaozhen228/Bayes-PFL}}, InvAD\footnote{\url{https://github.com/zhangzjn/ader}}, SubspaceAD\footnote{\url{https://github.com/CLendering/SubspaceAD}}, and AnomalyVFM\footnote{\url{https://github.com/MaticFuc/AnomalyVFM}}. Where necessary, data feeding pipelines were adjusted to support multi-identity few-shot verification without altering the core algorithmic architectures.

The fine-tuning-based baseline models {required updating only} a fully connected layer.
For CLIP-linear~\cite{CLIP}, only the fully connected layer was fine-tuned while the image encoder {kept frozen}. For other methods, we adopted their default training configurations.
SubspaceAD and AnomalyVFM use the DINOv2 ViT-L/14 backbone with registers, and their input images are resized to $672 \times 672$ following their official code. SubspaceAD models the genuine support images of the claimed identity without training. AnomalyVFM is trained on the support images of the training identities, with the genuine images as normal samples and the forgeries as anomalous samples whose anomaly mask is the whole image, since the datasets have no pixel-level annotations. To compare with them on the same backbone, we also evaluate PLAID with DINOv2 ViT-L/14 with registers~\cite{oquab2024dinov2,darcet2024registers}, using the same $224 \times 224$ input images and hyperparameters as for the other backbones.

Unless specified, methods were trained solely on the training set and evaluated on the test set of the testing split.
Notably, RegAD incorporated additional modeling using the support set.
PaDiM, SubspaceAD, and ours only perform modeling on support sets without training.

\subsection{Evaluation metrics}\label{sec:metrics}
During testing, we {conducted five trials} and recorded the average score for the area under the receiver operating characteristic curve (AUROC), maximum F1-score (F1-max), and the corresponding accuracy (ACC-max) for all the compared methods. Each metric is computed for every test identity separately and then averaged over the identities.
AUROC is threshold-independent and is our primary metric. For F1-max and ACC-max, the decision threshold $\gamma$ is set per identity to the value that maximizes the F1-score on that identity's test set, following the F1-max protocol commonly used in anomaly detection (\eg, PaDiM~\cite{padim}, RegAD~\cite{regad}, and MambaAD~\cite{he2024mambaad}). The same protocol is applied to all compared methods. Because the threshold is selected with the test labels, F1-max and ACC-max represent upper bounds of the threshold-dependent performance; in practical use, $\gamma$ would be estimated from the support set.
We also report the equal error rate (EER), i.e., the error rate at the threshold where the false acceptance rate equals the false rejection rate.

\section{Experimental results}

\subsection{Performance analysis of PLAID}

\begin{figure*}[!t]%
    \centering
    \includegraphics[width=0.95\textwidth]{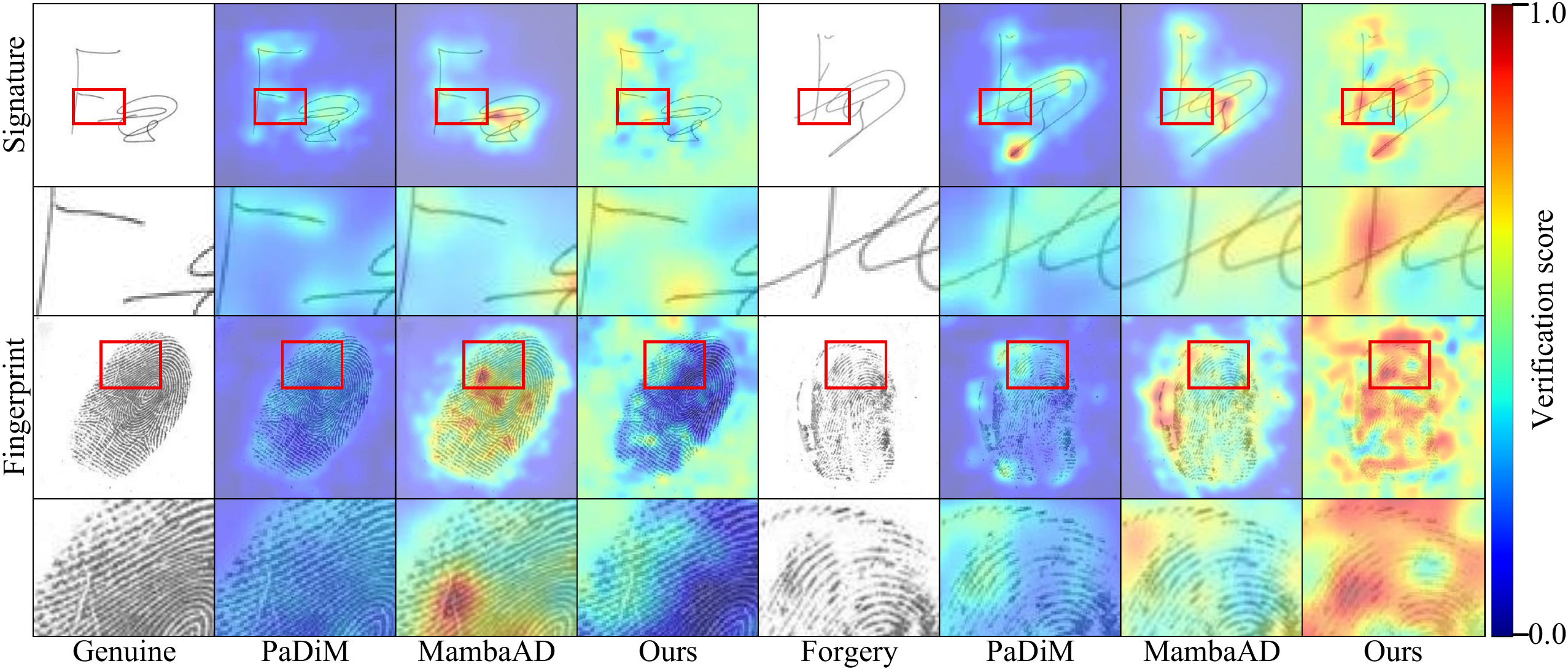}
    \caption{
    Visualization of heatmaps produced by PaDiM~\cite{padim}, MambaAD~\cite{he2024mambaad}, and our method on signature and fingerprint images. Warmer regions
correspond to areas with a higher risk of abnormal samples.
    }
    \label{fig:fig_visualization}
\end{figure*}

\textbf{Analysis on predicted heat maps.}
Fig.~\ref{fig:fig_visualization} visualizes the predicted verification scores with heat maps for signature and fingerprint images, illustrating both forgery and genuine cases.
In these heat maps, warmer regions correspond to areas with a higher risk of abnormal samples.
For example, in the signature case, the genuine one exhibits a distinct separation between two letters, while the forgery shows an intersection between them. Subtle differences in letters like ``F'' also explain why the forged signature appears less strongly colored in the heatmap.
We also observe this in fingerprints, where forged patterns differ from genuine ones and are effectively detected by our method.
The results demonstrate that our method effectively highlights suspicious regions in forged samples while assigning low-risk scores to genuine ones, showcasing its capability to distinguish between authentic and fraudulent samples.

\begin{figure}[!t]%
    \centering
    \includegraphics[width=0.485\textwidth]{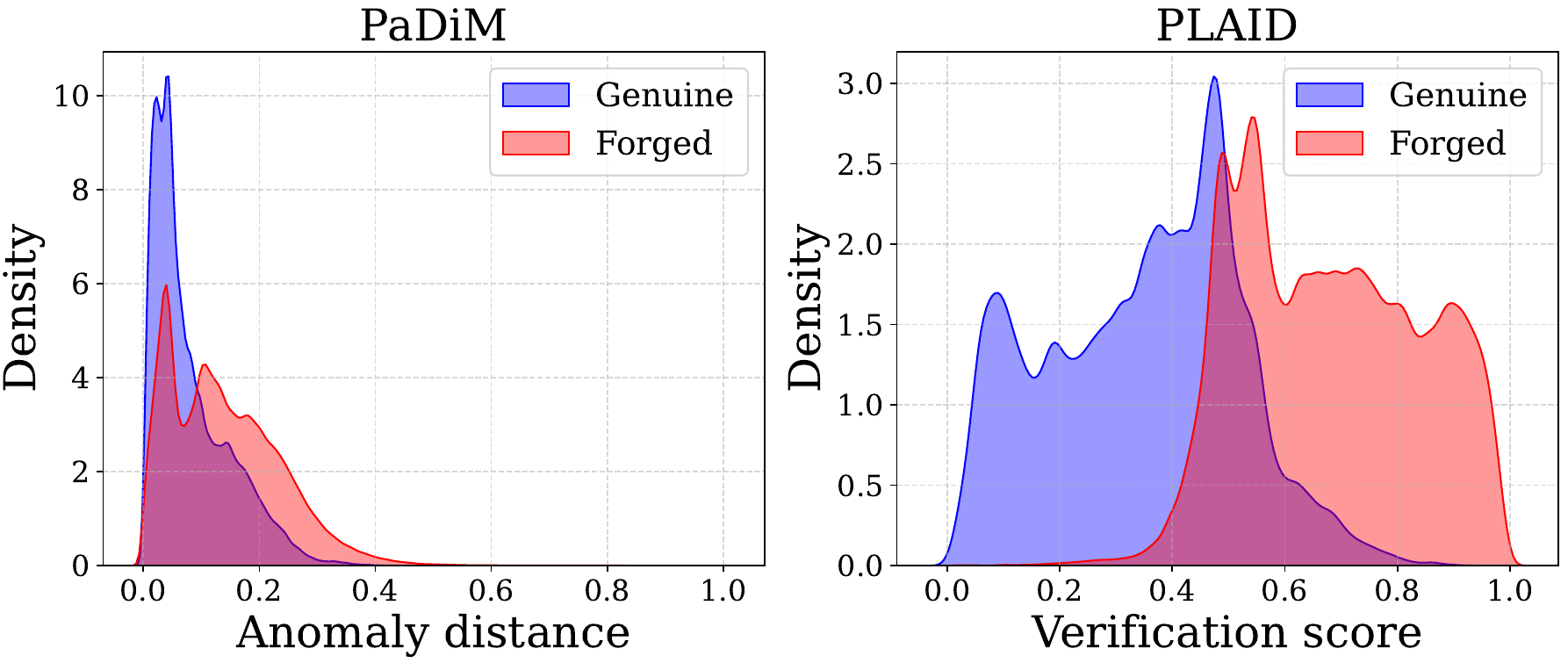}
    \caption{
    Visualization of density distributions for PaDiM~\cite{padim} and our PLAID on the Bengali test set. Density refers to the smoothed probability density.
    }
    \label{fig:fig_score_distribution_comparison}
\end{figure}

\textbf{Analysis on density distributions.}
As shown in Fig.~\ref{fig:fig_score_distribution_comparison}, we illustrate the density distribution of the predicted patch-level scores on the Bengali test set.
We evaluated the normalized anomaly distances from PaDiM~\cite{padim} and the verification scores from our PLAID for all image patches, highlighting the density distributions of these scores across the dataset.
Since PaDiM is a patch-based anomaly detection approach that relies on single distribution modeling, the score distributions of genuine and forged samples in PaDiM significantly overlap, indicating limited discriminative power when the differences between samples are subtle.
In contrast, our proposed PLAID method exhibits a much clearer separation between the density distributions of genuine and forged samples.
This demonstrates the enhanced discriminative ability of our approach in challenging scenarios.

\textbf{Discussion on Gaussian modeling assumption.}
To empirically check the Gaussian assumption, we analyzed the distribution of patch embeddings extracted from a ViT-base backbone (GELU activations) on the GPDS-Synthetic dataset using 100 genuine identities under the standard 8-shot setting (800 samples in total).
We use the identical multi-scale feature extraction pipeline as PLAID.
We fix the spatial position to the center patch of the feature map (index $\lfloor u \times v/2 \rfloor$ of the flattened spatial grid) and collect the activation values of all genuine support samples at that position for each channel.
Per channel, these 800 values are standardized to zero mean and unit variance, and a Quantile-Quantile (Q-Q) plot is drawn against theoretical $\mathcal{N}(0,1)$ quantiles; the coefficient of determination $R^2$ measures the linearity of the Q-Q alignment (i.e., how closely the empirical distribution matches a Gaussian distribution, the higher the better).

\begin{figure}[!t]
    \centering
        \includegraphics[width=\linewidth]{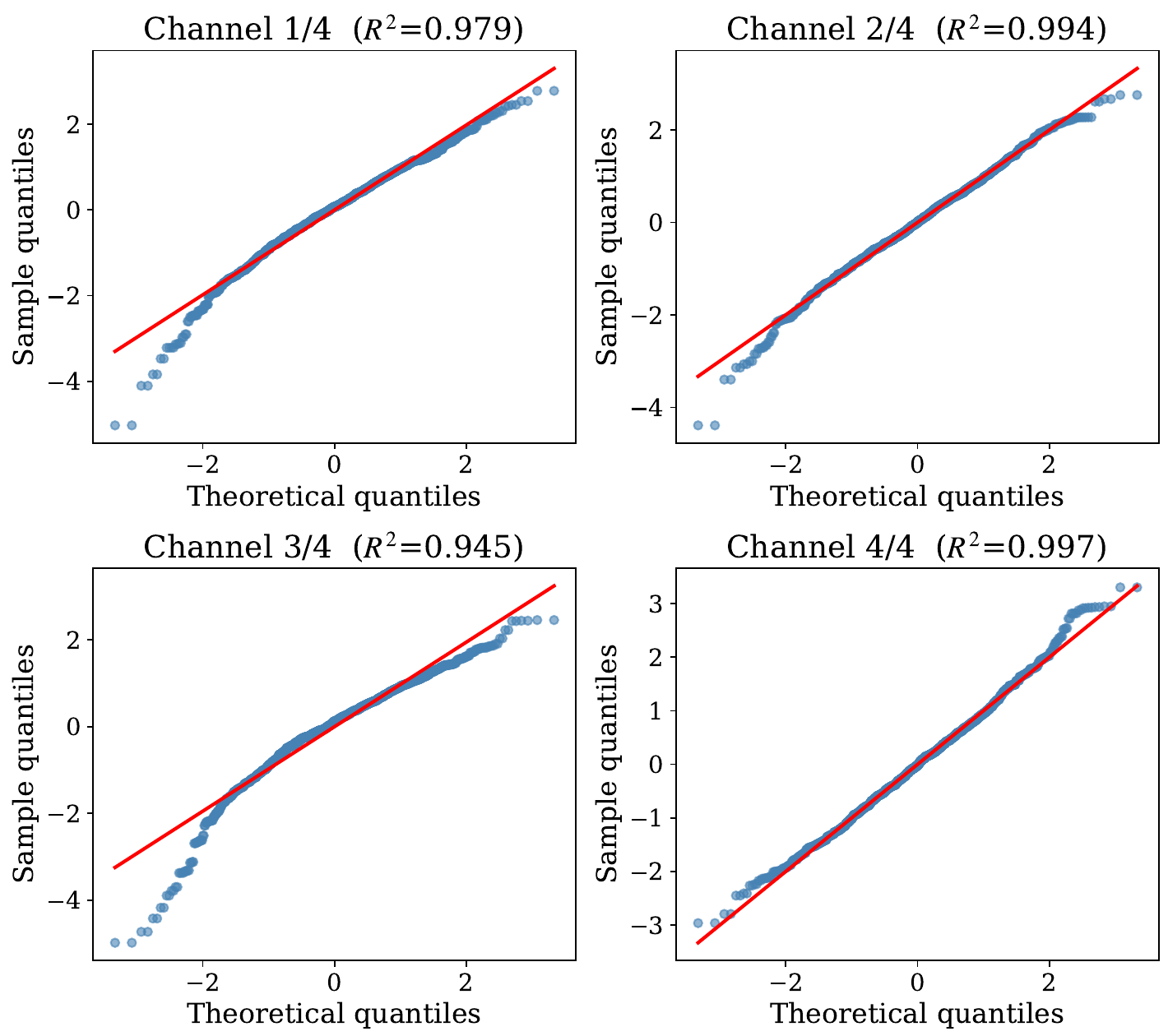}
    \caption{Per-channel Q-Q plots of patch embeddings extracted for ViT-Base (GELU) vs.\ the standard normal distribution on the GPDS-Synthetic  dataset. For the displayed channels, $R^2$ ranges from 0.945 to 0.997, i.e., the marginal distributions are approximately Gaussian.}
    \label{fig:gaussian_analysis}
\end{figure}

As shown in Fig.~\ref{fig:gaussian_analysis}, four channels are uniformly sampled from the non-degenerate channels for display.
The ViT-base embeddings are close to Gaussian ($R^2\in [0.945,0.997]$), which supports the Gaussian assumption as an approximation. Similar Gaussian approximations of patch embeddings are used in PaDiM~\cite{padim} and RegAD~\cite{regad}.

Since PLAID fits one Gaussian per identity, per position, and per class from only a few support images, we further examine this setting directly.
For every test identity of the 8 datasets, we take the support images of each class and apply the Shapiro--Wilk test~\cite{shapiro1965analysis} to every channel at the positions of a regular grid that covers the center, edges, and corners of the feature map (at most 196 positions).
With ViT-base, 7.0--19.5\% of the tests reject normality at the 0.05 level, and the median Q-Q $R^2$ of the standardized embeddings pooled over identities is 0.97--0.99, which is consistent with the Gaussian approximation.
With ResNet-18 and ResNet-152, the ReLU activations are skewed, and 32--67\% of the tests reject normality.
Even so, PLAID with these backbones still achieves 96.34\% and 97.49\% average AUROC (Section~\ref{sec:ablation}), and the per-identity AUROC shows little dependence on the per-identity rejection rate (Spearman $\rho=-0.15$, $-0.24$, and $-0.10$ for ResNet-18, ResNet-152, and ViT-base over the 371 test identities).
These results indicate that PLAID is robust to deviations from the Gaussian assumption.

\subsection{Ablation study}\label{sec:ablation}

\begin{table*}[!t]
    \centering
    \caption{Ablation study for network backbones (from top to bottom) across five signature and three fingerprint datasets (8-shot support images) using mean strategy. Fingerprint identities have only 5 genuine and 6--8 forgery support images. The best and second-best results are in \textbf{bold} and \underline{underline}, respectively. }
    \footnotesize
    \setlength{\tabcolsep}{2pt}
    \fitwidth{%
    \begin{tabular}{|c|ccc|ccc|ccc|ccc|}
        \hline
        \multirow{2}{*}{Network} & \multicolumn{3}{c|}{CEDAR} & \multicolumn{3}{c|}{GPDS-150} & \multicolumn{3}{c|}{Bengali} & \multicolumn{3}{c|}{Hindi} \\
         & \begin{tabular}[c]{@{}c@{}}AUROC\\(\%)\end{tabular} & \begin{tabular}[c]{@{}c@{}}F1-max\\(\%)\end{tabular} & \begin{tabular}[c]{@{}c@{}}ACC-max\\(\%)\end{tabular} & \begin{tabular}[c]{@{}c@{}}AUROC\\(\%)\end{tabular} & \begin{tabular}[c]{@{}c@{}}F1-max\\(\%)\end{tabular} & \begin{tabular}[c]{@{}c@{}}ACC-max\\(\%)\end{tabular} & \begin{tabular}[c]{@{}c@{}}AUROC\\(\%)\end{tabular} & \begin{tabular}[c]{@{}c@{}}F1-max\\(\%)\end{tabular} & \begin{tabular}[c]{@{}c@{}}ACC-max\\(\%)\end{tabular} & \begin{tabular}[c]{@{}c@{}}AUROC\\(\%)\end{tabular} & \begin{tabular}[c]{@{}c@{}}F1-max\\(\%)\end{tabular} & \begin{tabular}[c]{@{}c@{}}ACC-max\\(\%)\end{tabular} \\
        \hline
        ResNet-18 & 98.83{\scriptsize$\pm$0.35} & 97.86{\scriptsize$\pm$0.29} & 97.73{\scriptsize$\pm$0.38} & 97.88{\scriptsize$\pm$0.23} & 95.40{\scriptsize$\pm$0.41} & 96.27{\scriptsize$\pm$0.35} & 98.77{\scriptsize$\pm$0.42} & 97.60{\scriptsize$\pm$0.38} & 97.26{\scriptsize$\pm$0.42} & 99.57{\scriptsize$\pm$0.16} & 98.96{\scriptsize$\pm$0.42} & 98.82{\scriptsize$\pm$0.46} \\
        ResNet-34 & 99.10{\scriptsize$\pm$0.33} & 98.22{\scriptsize$\pm$0.30} & 98.18{\scriptsize$\pm$0.32} & 97.99{\scriptsize$\pm$0.25} & 95.67{\scriptsize$\pm$0.58} & 96.37{\scriptsize$\pm$0.48} & 98.97{\scriptsize$\pm$0.45} & 97.68{\scriptsize$\pm$0.61} & 97.37{\scriptsize$\pm$0.71} & 99.61{\scriptsize$\pm$0.22} & 99.05{\scriptsize$\pm$0.34} & 98.91{\scriptsize$\pm$0.39} \\
        ResNet-50 & 98.89{\scriptsize$\pm$0.38} & 98.11{\scriptsize$\pm$0.50} & 97.95{\scriptsize$\pm$0.57} & 98.17{\scriptsize$\pm$0.20} & 96.13{\scriptsize$\pm$0.29} & 96.80{\scriptsize$\pm$0.32} & 98.73{\scriptsize$\pm$0.51} & 97.48{\scriptsize$\pm$0.65} & 97.18{\scriptsize$\pm$0.68} & 99.45{\scriptsize$\pm$0.27} & 98.85{\scriptsize$\pm$0.44} & 98.68{\scriptsize$\pm$0.52} \\
        ResNet-101 & 99.31{\scriptsize$\pm$0.33} & 98.47{\scriptsize$\pm$0.30} & 98.41{\scriptsize$\pm$0.32} & 98.12{\scriptsize$\pm$0.26} & 96.34{\scriptsize$\pm$0.38} & 97.00{\scriptsize$\pm$0.33} & 99.13{\scriptsize$\pm$0.37} & 97.98{\scriptsize$\pm$0.60} & 97.74{\scriptsize$\pm$0.62} & 99.73{\scriptsize$\pm$0.12} & 99.23{\scriptsize$\pm$0.29} & 99.12{\scriptsize$\pm$0.33} \\
        ResNet-152 & 99.42{\scriptsize$\pm$0.31} & 98.44{\scriptsize$\pm$0.36} & 98.33{\scriptsize$\pm$0.43} & \textbf{98.42}{\scriptsize$\pm$0.11} & \underline{96.42}{\scriptsize$\pm$0.09} & \underline{97.10}{\scriptsize$\pm$0.09} & 99.18{\scriptsize$\pm$0.32} & 98.10{\scriptsize$\pm$0.32} & 97.89{\scriptsize$\pm$0.34} & 99.71{\scriptsize$\pm$0.13} & 99.20{\scriptsize$\pm$0.37} & 99.07{\scriptsize$\pm$0.43} \\
        \hline
        DenseNet-121 & 99.34{\scriptsize$\pm$0.25} & 98.63{\scriptsize$\pm$0.46} & 98.56{\scriptsize$\pm$0.49} & \underline{98.22}{\scriptsize$\pm$0.11} & \textbf{96.53}{\scriptsize$\pm$0.16} & \textbf{97.20}{\scriptsize$\pm$0.14} & 98.95{\scriptsize$\pm$0.41} & 97.70{\scriptsize$\pm$0.53} & 97.45{\scriptsize$\pm$0.55} & 99.45{\scriptsize$\pm$0.22} & 98.76{\scriptsize$\pm$0.48} & 98.56{\scriptsize$\pm$0.54} \\
        DenseNet-161 & 99.34{\scriptsize$\pm$0.28} & 98.50{\scriptsize$\pm$0.18} & 98.41{\scriptsize$\pm$0.17} & 98.15{\scriptsize$\pm$0.06} & 96.05{\scriptsize$\pm$0.27} & 96.77{\scriptsize$\pm$0.28} & 98.93{\scriptsize$\pm$0.43} & 97.79{\scriptsize$\pm$0.36} & 97.56{\scriptsize$\pm$0.38} & 99.40{\scriptsize$\pm$0.26} & 98.65{\scriptsize$\pm$0.49} & 98.43{\scriptsize$\pm$0.58} \\
        \hline
        ViT-base & 99.74{\scriptsize$\pm$0.17} & 99.17{\scriptsize$\pm$0.49} & 99.17{\scriptsize$\pm$0.49} & 94.58{\scriptsize$\pm$0.62} & 91.24{\scriptsize$\pm$0.68} & 92.47{\scriptsize$\pm$0.98} & 99.96{\scriptsize$\pm$0.02} & 99.80{\scriptsize$\pm$0.08} & 99.77{\scriptsize$\pm$0.09} & 99.70{\scriptsize$\pm$0.06} & 99.35{\scriptsize$\pm$0.04} & 99.28{\scriptsize$\pm$0.05} \\
        ViT-large & \textbf{100.00}{\scriptsize$\pm$0.00} & \textbf{100.00}{\scriptsize$\pm$0.00} & \textbf{100.00}{\scriptsize$\pm$0.00} & 97.12{\scriptsize$\pm$0.33} & 94.66{\scriptsize$\pm$0.33} & 95.27{\scriptsize$\pm$0.68} & \underline{99.98}{\scriptsize$\pm$0.01} & \underline{99.87}{\scriptsize$\pm$0.07} & \underline{99.85}{\scriptsize$\pm$0.08} & \underline{99.95}{\scriptsize$\pm$0.06} & \underline{99.86}{\scriptsize$\pm$0.17} & \underline{99.84}{\scriptsize$\pm$0.19} \\
        ViT-huge & \underline{99.97}{\scriptsize$\pm$0.03} & \underline{99.85}{\scriptsize$\pm$0.20} & \underline{99.85}{\scriptsize$\pm$0.21} & 97.06{\scriptsize$\pm$0.27} & 94.92{\scriptsize$\pm$0.43} & 95.77{\scriptsize$\pm$0.51} & 99.82{\scriptsize$\pm$0.05} & 99.67{\scriptsize$\pm$0.11} & 99.63{\scriptsize$\pm$0.13} & 99.72{\scriptsize$\pm$0.11} & 99.43{\scriptsize$\pm$0.14} & 99.35{\scriptsize$\pm$0.18} \\
        DINOv2 ViT-L/14 & 99.90{\scriptsize$\pm$0.10} & 99.70{\scriptsize$\pm$0.17} & 99.70{\scriptsize$\pm$0.17} & 97.18{\scriptsize$\pm$0.27} & 94.31{\scriptsize$\pm$0.49} & 95.10{\scriptsize$\pm$0.45} & \textbf{99.99}{\scriptsize$\pm$0.01} & \textbf{99.97}{\scriptsize$\pm$0.07} & \textbf{99.96}{\scriptsize$\pm$0.08} & \textbf{99.99}{\scriptsize$\pm$0.02} & \textbf{99.96}{\scriptsize$\pm$0.06} & \textbf{99.95}{\scriptsize$\pm$0.06} \\
        \hline
        ConvNeXt-tiny & 98.72{\scriptsize$\pm$0.50} & 98.05{\scriptsize$\pm$0.50} & 97.95{\scriptsize$\pm$0.51} & 95.98{\scriptsize$\pm$0.46} & 93.49{\scriptsize$\pm$0.32} & 94.53{\scriptsize$\pm$0.36} & 98.29{\scriptsize$\pm$0.55} & 96.97{\scriptsize$\pm$0.59} & 96.48{\scriptsize$\pm$0.72} & 97.74{\scriptsize$\pm$0.87} & 97.08{\scriptsize$\pm$0.57} & 96.60{\scriptsize$\pm$0.70} \\
        ConvNeXt-small & 98.45{\scriptsize$\pm$0.39} & 97.78{\scriptsize$\pm$0.54} & 97.65{\scriptsize$\pm$0.56} & 96.30{\scriptsize$\pm$0.38} & 93.70{\scriptsize$\pm$0.51} & 94.77{\scriptsize$\pm$0.57} & 97.94{\scriptsize$\pm$0.63} & 96.73{\scriptsize$\pm$0.55} & 96.19{\scriptsize$\pm$0.72} & 97.49{\scriptsize$\pm$1.03} & 97.07{\scriptsize$\pm$0.67} & 96.61{\scriptsize$\pm$0.81} \\
        ConvNeXt-base & 98.45{\scriptsize$\pm$0.43} & 97.86{\scriptsize$\pm$0.43} & 97.80{\scriptsize$\pm$0.41} & 95.99{\scriptsize$\pm$0.33} & 93.38{\scriptsize$\pm$0.56} & 94.33{\scriptsize$\pm$0.46} & 98.35{\scriptsize$\pm$0.48} & 97.08{\scriptsize$\pm$0.47} & 96.70{\scriptsize$\pm$0.48} & 97.92{\scriptsize$\pm$0.76} & 97.06{\scriptsize$\pm$0.51} & 96.62{\scriptsize$\pm$0.64} \\
        \hline
        ViM-tiny & 94.87{\scriptsize$\pm$1.14} & 93.17{\scriptsize$\pm$1.81} & 92.50{\scriptsize$\pm$2.55} & 81.83{\scriptsize$\pm$1.77} & 79.05{\scriptsize$\pm$1.62} & 80.37{\scriptsize$\pm$1.45} & 94.61{\scriptsize$\pm$0.56} & 93.86{\scriptsize$\pm$0.74} & 92.67{\scriptsize$\pm$1.05} & 96.45{\scriptsize$\pm$0.67} & 95.34{\scriptsize$\pm$1.07} & 94.58{\scriptsize$\pm$1.14} \\
        ViM-small & 91.82{\scriptsize$\pm$1.48} & 90.69{\scriptsize$\pm$2.38} & 90.08{\scriptsize$\pm$2.94} & 74.38{\scriptsize$\pm$1.42} & 72.70{\scriptsize$\pm$1.54} & 72.87{\scriptsize$\pm$2.07} & 94.74{\scriptsize$\pm$0.72} & 93.51{\scriptsize$\pm$1.24} & 92.30{\scriptsize$\pm$1.44} & 93.74{\scriptsize$\pm$0.88} & 92.73{\scriptsize$\pm$0.72} & 91.44{\scriptsize$\pm$0.75} \\
        ViM-base & 99.68{\scriptsize$\pm$0.21} & 99.21{\scriptsize$\pm$0.30} & 99.17{\scriptsize$\pm$0.32} & 94.84{\scriptsize$\pm$0.28} & 91.19{\scriptsize$\pm$0.40} & 92.57{\scriptsize$\pm$0.51} & 99.50{\scriptsize$\pm$0.09} & 98.64{\scriptsize$\pm$0.17} & 98.48{\scriptsize$\pm$0.20} & 99.58{\scriptsize$\pm$0.24} & 99.08{\scriptsize$\pm$0.45} & 98.94{\scriptsize$\pm$0.55} \\
        \hline
        \hline
        \multirow{2}{*}{Network} & \multicolumn{3}{c|}{GPDS-Synthetic} & \multicolumn{3}{c|}{Digital Persona} & \multicolumn{3}{c|}{Green Bit} & \multicolumn{3}{c|}{Biometrika} \\
         & \begin{tabular}[c]{@{}c@{}}AUROC\\(\%)\end{tabular} & \begin{tabular}[c]{@{}c@{}}F1-max\\(\%)\end{tabular} & \begin{tabular}[c]{@{}c@{}}ACC-max\\(\%)\end{tabular} & \begin{tabular}[c]{@{}c@{}}AUROC\\(\%)\end{tabular} & \begin{tabular}[c]{@{}c@{}}F1-max\\(\%)\end{tabular} & \begin{tabular}[c]{@{}c@{}}ACC-max\\(\%)\end{tabular} & \begin{tabular}[c]{@{}c@{}}AUROC\\(\%)\end{tabular} & \begin{tabular}[c]{@{}c@{}}F1-max\\(\%)\end{tabular} & \begin{tabular}[c]{@{}c@{}}ACC-max\\(\%)\end{tabular} & \begin{tabular}[c]{@{}c@{}}AUROC\\(\%)\end{tabular} & \begin{tabular}[c]{@{}c@{}}F1-max\\(\%)\end{tabular} & \begin{tabular}[c]{@{}c@{}}ACC-max\\(\%)\end{tabular} \\
        \hline
        ResNet-18 & 93.55{\scriptsize$\pm$0.18} & 91.89{\scriptsize$\pm$0.19} & 90.53{\scriptsize$\pm$0.28} & 90.22{\scriptsize$\pm$0.43} & 92.99{\scriptsize$\pm$0.24} & 89.87{\scriptsize$\pm$0.30} & 99.74{\scriptsize$\pm$0.00} & 99.57{\scriptsize$\pm$0.00} & 99.45{\scriptsize$\pm$0.00} & 92.13{\scriptsize$\pm$0.78} & 93.31{\scriptsize$\pm$0.47} & 90.89{\scriptsize$\pm$0.71} \\
        ResNet-34 & 94.02{\scriptsize$\pm$0.15} & 92.22{\scriptsize$\pm$0.26} & 90.96{\scriptsize$\pm$0.30} & 89.53{\scriptsize$\pm$0.43} & 92.46{\scriptsize$\pm$0.09} & 89.57{\scriptsize$\pm$0.25} & 99.72{\scriptsize$\pm$0.04} & 99.48{\scriptsize$\pm$0.01} & 99.38{\scriptsize$\pm$0.00} & 92.26{\scriptsize$\pm$0.39} & 94.01{\scriptsize$\pm$0.27} & 91.79{\scriptsize$\pm$0.45} \\
        ResNet-50 & 93.85{\scriptsize$\pm$0.19} & 92.13{\scriptsize$\pm$0.19} & 90.79{\scriptsize$\pm$0.28} & 92.56{\scriptsize$\pm$0.59} & 94.30{\scriptsize$\pm$0.18} & 92.16{\scriptsize$\pm$0.51} & 99.83{\scriptsize$\pm$0.00} & 99.77{\scriptsize$\pm$0.00} & 99.73{\scriptsize$\pm$0.00} & 92.55{\scriptsize$\pm$0.28} & 94.00{\scriptsize$\pm$0.30} & 91.79{\scriptsize$\pm$0.36} \\
        ResNet-101 & \underline{94.20}{\scriptsize$\pm$0.16} & 92.55{\scriptsize$\pm$0.27} & 91.31{\scriptsize$\pm$0.35} & 93.11{\scriptsize$\pm$0.54} & 94.46{\scriptsize$\pm$0.29} & 92.30{\scriptsize$\pm$0.49} & 99.57{\scriptsize$\pm$0.06} & 99.45{\scriptsize$\pm$0.07} & 99.32{\scriptsize$\pm$0.12} & 93.24{\scriptsize$\pm$0.56} & 94.29{\scriptsize$\pm$0.23} & 92.30{\scriptsize$\pm$0.30} \\
        ResNet-152 & \textbf{94.55}{\scriptsize$\pm$0.11} & \textbf{92.80}{\scriptsize$\pm$0.24} & \textbf{91.67}{\scriptsize$\pm$0.30} & 93.19{\scriptsize$\pm$0.36} & 94.56{\scriptsize$\pm$0.16} & 92.38{\scriptsize$\pm$0.23} & 99.86{\scriptsize$\pm$0.05} & 99.78{\scriptsize$\pm$0.01} & 99.73{\scriptsize$\pm$0.00} & 95.56{\scriptsize$\pm$0.37} & 96.03{\scriptsize$\pm$0.32} & 94.69{\scriptsize$\pm$0.45} \\
        \hline
        DenseNet-121 & \textbf{94.55}{\scriptsize$\pm$0.19} & \underline{92.79}{\scriptsize$\pm$0.26} & \underline{91.64}{\scriptsize$\pm$0.27} & 93.01{\scriptsize$\pm$0.39} & 94.86{\scriptsize$\pm$0.20} & 92.84{\scriptsize$\pm$0.49} & 99.68{\scriptsize$\pm$0.04} & 99.45{\scriptsize$\pm$0.07} & 99.32{\scriptsize$\pm$0.12} & 92.34{\scriptsize$\pm$0.36} & 93.68{\scriptsize$\pm$0.24} & 91.49{\scriptsize$\pm$0.31} \\
        DenseNet-161 & 94.17{\scriptsize$\pm$0.15} & 92.43{\scriptsize$\pm$0.20} & 91.21{\scriptsize$\pm$0.18} & 93.38{\scriptsize$\pm$0.36} & 94.77{\scriptsize$\pm$0.13} & 92.60{\scriptsize$\pm$0.15} & 99.79{\scriptsize$\pm$0.09} & 99.57{\scriptsize$\pm$0.12} & 99.49{\scriptsize$\pm$0.15} & 93.82{\scriptsize$\pm$0.44} & 94.54{\scriptsize$\pm$0.40} & 92.52{\scriptsize$\pm$0.54} \\
        \hline
        ViT-base & 88.24{\scriptsize$\pm$0.44} & 88.10{\scriptsize$\pm$0.35} & 85.52{\scriptsize$\pm$0.43} & \textbf{99.30}{\scriptsize$\pm$0.08} & \textbf{99.31}{\scriptsize$\pm$0.09} & \textbf{99.01}{\scriptsize$\pm$0.15} & \textbf{100.00}{\scriptsize$\pm$0.00} & \textbf{100.00}{\scriptsize$\pm$0.00} & \textbf{100.00}{\scriptsize$\pm$0.00} & \textbf{99.68}{\scriptsize$\pm$0.07} & \underline{99.43}{\scriptsize$\pm$0.17} & \underline{99.23}{\scriptsize$\pm$0.23} \\
        ViT-large & 93.58{\scriptsize$\pm$0.24} & 92.18{\scriptsize$\pm$0.29} & 90.69{\scriptsize$\pm$0.42} & \underline{99.09}{\scriptsize$\pm$0.05} & \underline{99.10}{\scriptsize$\pm$0.17} & \underline{98.85}{\scriptsize$\pm$0.23} & 99.87{\scriptsize$\pm$0.00} & 99.70{\scriptsize$\pm$0.00} & 99.65{\scriptsize$\pm$0.00} & 99.52{\scriptsize$\pm$0.05} & 99.35{\scriptsize$\pm$0.01} & 99.18{\scriptsize$\pm$0.00} \\
        ViT-huge & 92.54{\scriptsize$\pm$0.17} & 91.41{\scriptsize$\pm$0.20} & 89.69{\scriptsize$\pm$0.27} & 97.02{\scriptsize$\pm$0.37} & 97.53{\scriptsize$\pm$0.12} & 96.65{\scriptsize$\pm$0.23} & 99.87{\scriptsize$\pm$0.00} & 99.70{\scriptsize$\pm$0.00} & 99.65{\scriptsize$\pm$0.00} & 99.33{\scriptsize$\pm$0.11} & 99.28{\scriptsize$\pm$0.09} & 99.07{\scriptsize$\pm$0.15} \\
        DINOv2 ViT-L/14 & 91.83{\scriptsize$\pm$0.12} & 90.75{\scriptsize$\pm$0.27} & 88.90{\scriptsize$\pm$0.32} & 98.27{\scriptsize$\pm$0.23} & 98.49{\scriptsize$\pm$0.12} & 98.00{\scriptsize$\pm$0.19} & \textbf{100.00}{\scriptsize$\pm$0.00} & \textbf{100.00}{\scriptsize$\pm$0.00} & \textbf{100.00}{\scriptsize$\pm$0.00} & \underline{99.62}{\scriptsize$\pm$0.10} & \textbf{99.60}{\scriptsize$\pm$0.00} & \textbf{99.45}{\scriptsize$\pm$0.00} \\
        \hline
        ConvNeXt-tiny & 91.45{\scriptsize$\pm$0.09} & 90.15{\scriptsize$\pm$0.16} & 88.33{\scriptsize$\pm$0.25} & 86.24{\scriptsize$\pm$0.60} & 92.12{\scriptsize$\pm$0.29} & 88.67{\scriptsize$\pm$0.42} & \textbf{100.00}{\scriptsize$\pm$0.00} & \textbf{100.00}{\scriptsize$\pm$0.00} & \textbf{100.00}{\scriptsize$\pm$0.00} & 94.01{\scriptsize$\pm$0.14} & 95.19{\scriptsize$\pm$0.22} & 93.28{\scriptsize$\pm$0.36} \\
        ConvNeXt-small & 91.34{\scriptsize$\pm$0.15} & 90.14{\scriptsize$\pm$0.20} & 88.30{\scriptsize$\pm$0.27} & 84.86{\scriptsize$\pm$0.53} & 91.55{\scriptsize$\pm$0.22} & 87.96{\scriptsize$\pm$0.23} & \underline{99.98}{\scriptsize$\pm$0.04} & \underline{99.96}{\scriptsize$\pm$0.09} & \underline{99.95}{\scriptsize$\pm$0.12} & 92.26{\scriptsize$\pm$0.28} & 93.72{\scriptsize$\pm$0.38} & 91.42{\scriptsize$\pm$0.57} \\
        ConvNeXt-base & 90.72{\scriptsize$\pm$0.10} & 89.62{\scriptsize$\pm$0.04} & 87.61{\scriptsize$\pm$0.04} & 86.14{\scriptsize$\pm$0.40} & 91.57{\scriptsize$\pm$0.26} & 88.10{\scriptsize$\pm$0.37} & \textbf{100.00}{\scriptsize$\pm$0.00} & \textbf{100.00}{\scriptsize$\pm$0.00} & \textbf{100.00}{\scriptsize$\pm$0.00} & 94.52{\scriptsize$\pm$0.37} & 95.42{\scriptsize$\pm$0.39} & 93.61{\scriptsize$\pm$0.58} \\
        \hline
        ViM-tiny & 71.17{\scriptsize$\pm$0.66} & 78.79{\scriptsize$\pm$0.26} & 71.66{\scriptsize$\pm$0.56} & 76.43{\scriptsize$\pm$0.74} & 86.91{\scriptsize$\pm$0.40} & 81.71{\scriptsize$\pm$0.96} & 90.82{\scriptsize$\pm$1.10} & 91.59{\scriptsize$\pm$0.80} & 89.27{\scriptsize$\pm$1.29} & 83.86{\scriptsize$\pm$0.80} & 88.59{\scriptsize$\pm$0.45} & 85.16{\scriptsize$\pm$0.68} \\
        ViM-small & 68.51{\scriptsize$\pm$0.73} & 77.83{\scriptsize$\pm$0.31} & 69.85{\scriptsize$\pm$0.71} & 68.14{\scriptsize$\pm$0.98} & 83.08{\scriptsize$\pm$0.53} & 75.33{\scriptsize$\pm$0.93} & 85.58{\scriptsize$\pm$0.90} & 89.28{\scriptsize$\pm$0.59} & 85.69{\scriptsize$\pm$0.69} & 74.74{\scriptsize$\pm$1.48} & 84.99{\scriptsize$\pm$0.61} & 79.69{\scriptsize$\pm$0.91} \\
        ViM-base & 89.33{\scriptsize$\pm$0.23} & 88.32{\scriptsize$\pm$0.23} & 86.04{\scriptsize$\pm$0.41} & 93.49{\scriptsize$\pm$0.40} & 94.76{\scriptsize$\pm$0.23} & 93.09{\scriptsize$\pm$0.46} & 99.79{\scriptsize$\pm$0.14} & 99.53{\scriptsize$\pm$0.27} & 99.43{\scriptsize$\pm$0.36} & 95.57{\scriptsize$\pm$0.16} & 96.76{\scriptsize$\pm$0.18} & 95.64{\scriptsize$\pm$0.25} \\
        \hline
    \end{tabular}}
    \label{tab:signature_ablation}
\end{table*}

\textbf{Ablation study on backbone networks.} To analyze the performance of our method across different backbone networks, we conducted extensive experiments on the 8 benchmark datasets mentioned above.
Specifically, we evaluate the impact of varied architectural designs by extracting features from three hierarchical extraction stages ($l=3$) as detailed in Table~\ref{tab:backbone_multistage_configs}.
Moreover, we examine the impact of network depth and architectural variations on the effectiveness of our method.
We evaluate 17 widely used backbones, including ResNet~\cite{He_2016_CVPR}, DenseNet~\cite{huang2017densely},  Vision Transformer (ViT)~\cite{dosovitskiy2021an}, DINOv2~\cite{oquab2024dinov2}, ConvNeXt~\cite{liu2022convnet}, and Vision Mamba (ViM)~\cite{vim2024zhu}.
To reduce the dimensionality of the activation vectors, we uniformly downsampled the channel dimension by keeping every 16th channel of each stage before concatenation, so the dimension $c$ in Table~\ref{tab:backbone_multistage_configs} is $\sum_{i=1}^{l}\hat{c}_i/16$. The exception is ConvNeXt, which keeps all channels, so $c=\sum_{i=1}^{l}\hat{c}_i$.

{\emergencystretch=2em
To further explicitly demonstrate the adaptability of our method, Table~\ref{tab:signature_ablation} presents the performance of PLAID across 17 different backbones. This extensive ablation study confirms that our PLAID can seamlessly integrate with a wide variety of deep feature extractors.
Among these, ResNet architectures exhibit reliable performance, with deeper variants generally outperforming shallower counterparts. For example, on the CEDAR dataset, ResNet-101 achieves an AUROC of 99.31\%, surpassing ResNet-18, which reaches 98.83\%. Similarly, ResNet-152 achieves an AUROC of 98.42\% on the GPDS-150 dataset, the highest within the ResNet family.
This underscores the benefits of increased depth in capturing more discriminative features.
ConvNeXt backbones, while competitive, {generally lag behind ResNet and DenseNet} on datasets requiring fine-grained feature discrimination.
For instance, ConvNeXt-tiny achieves an AUROC of 91.45\% on GPDS-Synthetic, compared to 93.55\% with ResNet-18.
DenseNets show robust performance on most datasets. {Its densely connected layers facilitate} better feature reuse and enhanced gradient flow, which is particularly beneficial for patch-level modeling.
For instance, DenseNet-121 achieves an AUROC of 94.55\% on the GPDS-Synthetic dataset, matching the top-performing ResNet-152 as the joint best backbone on that benchmark.
The dense patch correlations captured by the ViT architecture~\cite{dosovitskiy2021an} provide highly discriminative spatial relationships that translate to more robust verification scores. For example, ViT-base achieves an AUROC of 99.30\% on the Digital Persona dataset, the highest among all evaluated backbones on that benchmark, and DINOv2 ViT-L/14 achieves the highest AUROC on Bengali and Hindi (99.99\% on both).\par}

Overall, our method exhibits strong generalization across different biometric modalities. No single backbone is best on every dataset: ViT backbones (including DINOv2) achieve the highest AUROC on CEDAR, Bengali, Hindi, and the three fingerprint datasets, whereas ResNet-152 is best on GPDS-150 and ties with DenseNet-121 on GPDS-Synthetic.

\begin{table*}[!t]
    \centering
    \caption{Ablation study on spatial aggregation strategy, including max-pooling, mean-pooling, top-5 average, and voting, on CEDAR and Green Bit datasets under the 8-shot setting. Best per row in \textbf{bold}; $^\dagger$ denotes our default choice.}
    \footnotesize\setlength{\tabcolsep}{3pt}
\fitwidth{$
    \begin{tabular}{|c|c|cc|cc|cc|cc|}
        \hline
        \multirow{3}{*}{Source} & \multirow{3}{*}{Network} & \multicolumn{2}{c|}{{Max}} & \multicolumn{2}{c|}{Mean$^\dagger$} & \multicolumn{2}{c|}{Top-5} & \multicolumn{2}{c|}{Voting} \\
         &  & CEDAR & Green Bit & CEDAR & Green Bit & CEDAR & Green Bit & CEDAR & Green Bit \\
         &  & AUROC (\%) & AUROC (\%) & AUROC (\%) & AUROC (\%) & AUROC (\%) & AUROC (\%) & AUROC (\%) & AUROC (\%) \\
        \hline
        CVPR16 & ResNet-152 & 98.39$\pm$0.62 & 96.80$\pm$0.28 & \textbf{99.42}$\pm$0.31 & \textbf{99.86}$\pm$0.05 & 98.42$\pm$0.64 & 96.83$\pm$0.30 & 99.24$\pm$0.33 & 99.85$\pm$0.04 \\
        CVPR17 & DenseNet-161 & 96.94$\pm$0.20 & 98.86$\pm$0.11 & \textbf{99.34}$\pm$0.28 & \textbf{99.79}$\pm$0.09 & 96.93$\pm$0.21 & 98.90$\pm$0.10 & 99.22$\pm$0.32 & \textbf{99.79}$\pm$0.00 \\
        CVPR22 & ConvNeXt-base & 95.80$\pm$0.56 & 97.32$\pm$0.29 & \textbf{98.45}$\pm$0.43 & \textbf{100.00}$\pm$0.00 & 95.80$\pm$0.56 & 97.31$\pm$0.26 & 98.13$\pm$0.46 & \textbf{100.00}$\pm$0.00 \\
        ICLR21 & ViT-base & 96.45$\pm$0.66 & 97.51$\pm$0.17 & 99.74$\pm$0.17 & \textbf{100.00}$\pm$0.00 & 96.45$\pm$0.66 & 97.48$\pm$0.20 & \textbf{99.76}$\pm$0.15 & \textbf{100.00}$\pm$0.00 \\
        ICML24 & ViM-base & 90.31$\pm$1.73 & 82.76$\pm$1.19 & \textbf{99.68}$\pm$0.21 & \textbf{99.79}$\pm$0.14 & 90.11$\pm$1.68 & 83.03$\pm$1.18 & 99.67$\pm$0.23 & \textbf{99.79}$\pm$0.15 \\
        \hline
    \end{tabular}
    $}
    \label{tab:aggregation_ablation}
\end{table*}

\textbf{Ablation study on spatial aggregation strategy.} PLAID produces a patch-level log-likelihood ratio score for every spatial location within the query image. To obtain the final verification decision, these scores must be aggregated into a single scalar. Before aggregation, all patch scores are normalized to $(0, 1)$ via the Sigmoid function. We evaluate four candidate aggregation mechanisms: max-pooling (selecting the single highest patch score), mean-pooling (averaging all patch scores), top-5 average (averaging the 5 highest scores), and voting (the fraction of patches whose normalized score exceeds $0.5$).

Table~\ref{tab:aggregation_ablation} reports the AUROC on two representative datasets, CEDAR (handwritten signatures) and Green Bit (fingerprints), under the 8-shot setting across five backbone architectures. Mean-pooling achieves the highest AUROC in the majority of configurations, indicating that averaging across all patches provides a highly stable global similarity estimate. Voting performs within 0.4 points of mean-pooling. Max-pooling and top-5 averaging are about 0.9--3.3 points lower for the CNN and ViT backbones and much lower for ViM-base (\eg, 82.76\% vs.\ 99.79\% on Green Bit). Mean-pooling is therefore adopted as our default aggregation strategy.

\begin{table*}[!t]
    \centering
    \caption{Ablation study on model components. AUROC (\%) and EER (\%) are averaged over the 8 datasets under the 8-shot setting (5 runs each). ``Patch'': patch-level modeling; ``Forgery'': the forgery samples are used; ``Subspace'': the Gaussian-driven subspace learning of Eqs.~(\ref{equ:winthin_class_variance})--(\ref{equ:b_weight}) is used. R18, R152, ViT, and DINOv2 denote ResNet-18, ResNet-152, ViT-base, and DINOv2 ViT-L/14, and ``Avg.'' is the average over the four backbones.}\label{tab:component_ablation}
    \footnotesize\setlength{\tabcolsep}{3pt}
    \fitwidth{
        \begin{tabular}{|l|ccc|ccccc|ccccc|}
        \hline
        \multirow{2}{*}{Variant} & \multirow{2}{*}{Patch} & \multirow{2}{*}{Forgery} & \multirow{2}{*}{Subspace} & \multicolumn{5}{c|}{AUROC $\uparrow$} & \multicolumn{5}{c|}{EER $\downarrow$} \\
         & & & & R18 & R152 & ViT & DINOv2 & Avg. & R18 & R152 & ViT & DINOv2 & Avg. \\
        \hline
        (a) Global feature & \ding{55} & \checkmark & \checkmark & 91.55 & 94.22 & 93.66 & 95.62 & 93.76 & 11.46 & 8.88 & 9.88 & 6.86 & 9.27 \\
        (b) Genuine only & \checkmark & \ding{55} & \ding{55} & 88.55 & 90.64 & 94.75 & 95.64 & 92.40 & 16.01 & 14.38 & 9.79 & 8.75 & 12.23 \\
        (c) Gaussian likelihood ratio & \checkmark & \checkmark & \ding{55} & 95.91 & 97.19 & 97.38 & 97.95 & 97.11 & 7.83 & 6.12 & 5.12 & 4.22 & 5.82 \\
        (d) Mahalanobis difference & \checkmark & \checkmark & \ding{55} & 96.07 & 97.20 & 97.38 & 97.95 & 97.15 & 7.84 & 6.07 & 5.12 & 4.22 & 5.81 \\
        (e) Identity covariance & \checkmark & \checkmark & \ding{55} & 94.75 & 95.70 & 96.48 & 96.06 & 95.75 & 9.78 & 8.07 & 6.34 & 7.30 & 7.87 \\
        \hline
        PLAID (default) & \checkmark & \checkmark & \checkmark & \textbf{96.34} & \textbf{97.49} & \textbf{97.65} & \textbf{98.35} & \textbf{97.46} & \textbf{7.24} & \textbf{5.54} & \textbf{4.53} & \textbf{3.51} & \textbf{5.21} \\
        \hline
    \end{tabular}}
\end{table*}

\textbf{Ablation study on model components.} Table~\ref{tab:component_ablation} reports the AUROC and EER of PLAID and five variants averaged over the 8 datasets (5 runs each) for four backbones. To identify which design of PLAID contributes to its performance, each variant changes one component. All variants use the same support sets, test sets, and post-processing.
(a) \emph{Global feature}: the patch embeddings of each image are averaged into a single vector before Gaussian modeling and subspace learning, which removes patch-level modeling.
(b) \emph{Genuine only}: only the genuine Gaussian is fitted at each position, and the Mahalanobis distance to it is used as the patch score, similar to PaDiM~\cite{padim} but with the features of PLAID; no forgery samples are used.
(c) \emph{Gaussian likelihood ratio}: both class Gaussians are kept with their own covariance matrices, and the patch score is their log-likelihood ratio, without the shared-covariance projection of Eqs.~(\ref{equ:winthin_class_variance})--(\ref{equ:b_weight}).
(d) \emph{Mahalanobis difference}: variant (c) without the log-determinant term.
(e) \emph{Identity covariance}: $\hat{\boldsymbol{\Sigma}}$ in Eq.~(\ref{equ:winthin_class_variance}) is replaced by the identity matrix.

Compared with variant (a), PLAID improves the average AUROC by 4.79, 3.27, 3.99, and 2.73 points with ResNet-18, ResNet-152, ViT-base, and DINOv2 ViT-L/14, respectively, which shows the benefit of patch-level modeling.
Compared with variant (b), PLAID improves the average AUROC by 7.79, 6.85, 2.90, and 2.71 points, which shows the importance of modeling the forgery distribution.
Compared with variants (c) and (d), which also model both distributions at the patch level, PLAID further improves the average AUROC by 0.27--0.43 points with all four backbones, while requiring only one matrix inversion per position.
Compared with variant (e), PLAID improves the average AUROC by 1.59, 1.79, 1.17, and 2.29 points, which shows the contribution of the covariance matrices.
Averaged over the four backbones, PLAID obtains the highest AUROC (97.46\%) and the lowest EER (5.21\%).

\begin{table*}[!t]
    \centering
    \caption{Comparison with other classifiers on the same patch embeddings. ``Subspace'': the Gaussian-driven subspace learning of Eqs.~(\ref{equ:winthin_class_variance})--(\ref{equ:b_weight}) is used. AUROC (\%) and EER (\%) are averaged over the 8 datasets under the 8-shot setting (5 runs each). R18, R152, ViT, and DINOv2 denote ResNet-18, ResNet-152, ViT-base, and DINOv2 ViT-L/14, and ``Avg.'' is the average over the four backbones.}\label{tab:classifier_comparison}
    \footnotesize\setlength{\tabcolsep}{3pt}
    \fitwidth{
        \begin{tabular}{|l|c|ccccc|ccccc|}
        \hline
        \multirow{2}{*}{Variant} & \multirow{2}{*}{Subspace} & \multicolumn{5}{c|}{AUROC $\uparrow$} & \multicolumn{5}{c|}{EER $\downarrow$} \\
         & & R18 & R152 & ViT & DINOv2 & Avg. & R18 & R152 & ViT & DINOv2 & Avg. \\
        \hline
        PLAID (SVM) & \ding{55} & \textbf{96.35} & 97.27 & \textbf{97.69} & 97.89 & 97.30 & 7.38 & 6.06 & 4.99 & 4.49 & 5.73 \\
        PLAID (LR) & \ding{55} & 96.12 & 97.08 & 97.43 & 97.56 & 97.05 & 7.82 & 6.31 & 5.27 & 5.14 & 6.13 \\
        PLAID (default) & \checkmark & 96.34 & \textbf{97.49} & 97.65 & \textbf{98.35} & \textbf{97.46} & \textbf{7.24} & \textbf{5.54} & \textbf{4.53} & \textbf{3.51} & \textbf{5.21} \\
        \hline
    \end{tabular}}
\end{table*}

\textbf{Comparison with other classifiers.} PLAID derives its decision function from the Gaussian distributions of the genuine and forgery classes at each patch position. Table~\ref{tab:classifier_comparison} compares PLAID with two variants that replace the Gaussian-driven subspace learning with a linear support vector machine (SVM) or logistic regression (LR), trained on the concatenated patch embeddings of the same support images.
PLAID obtains the lowest EER with all four backbones. Averaged over the four backbones, it obtains the highest AUROC (97.46\% vs.\ 97.30\% for PLAID (SVM) and 97.05\% for PLAID (LR)) and the lowest EER (5.21\% vs.\ 5.73\% and 6.13\%).
Moreover, SVM and LR fit one hyperplane over all positions by iterative optimization, whereas PLAID models each position separately and computes its projections in closed form.

\begin{table}[!t]
    \centering
    \caption{Sensitivity to $\epsilon$ (Eq.~(\ref{equ:cov}), with $\lambda=10^{-5}$) and $\lambda$ (Eq.~(\ref{equ:winthin_class_variance}), with $\epsilon=0.01$). AUROC (\%) is averaged over the 8 datasets under the 8-shot setting (5 runs each). $^\dagger$ denotes the default value.}\label{tab:eps_lambda}
    \footnotesize
        \begin{tabular}{|c|c|ccc|}
        \hline
        Constant & Value & ResNet-18 & ResNet-152 & ViT-base \\
        \hline
        \multirow{5}{*}{$\epsilon$} & 0 & 96.52 & 97.78 & 97.49 \\
         & 0.001 & 96.60 & 97.61 & 97.64 \\
         & 0.01$^\dagger$ & 96.34 & 97.49 & 97.65 \\
         & 0.1 & 95.64 & 96.98 & 97.65 \\
         & 1 & 94.97 & 96.13 & 97.66 \\
        \hline
        \multirow{5}{*}{$\lambda$} & 0 & 96.35 & 97.47 & 97.65 \\
         & $10^{-5}$$^\dagger$ & 96.34 & 97.49 & 97.65 \\
         & $10^{-3}$ & 96.32 & 97.46 & 97.65 \\
         & 0.1 & 95.54 & 96.90 & 97.65 \\
         & 0.5 & 94.94 & 96.13 & 97.66 \\
        \hline
    \end{tabular}
\end{table}

\textbf{Sensitivity to $\epsilon$ and $\lambda$.} Table~\ref{tab:eps_lambda} varies $\epsilon$ in Eq.~(\ref{equ:cov}) with $\lambda=10^{-5}$, and $\lambda$ in Eq.~(\ref{equ:winthin_class_variance}) with $\epsilon=0.01$.
For $\lambda \le 10^{-3}$, the average AUROC changes by at most 0.03 points, and for $\epsilon \in [0, 0.01]$, it changes by at most 0.29 points. ViT-base is insensitive to both constants over the whole range.
These results show that PLAID is robust to the choice of $\epsilon$ and $\lambda$.

{
\textbf{Number of support images.} Table~\ref{tab:num_support} reports the performance of PLAID with fewer support images. In the first block, $k$ genuine and $k$ forgery images are used. In the second block, 8 genuine images (5 for the fingerprint datasets) are used and only the number of forgery images $k_f$ changes.
With $k=2$, PLAID obtains average AUROCs of 90.16\%, 91.78\%, 92.56\%, and 92.89\% with ResNet-18, ResNet-152, ViT-base, and DINOv2 ViT-L/14, which are already higher than the 8-shot average AUROCs of 10 of the 12 baselines in Section~\ref{sec:comparison_sota} (at most 88.81\%), the exceptions being Bayes-PFL (93.68\%) and AnomalyVFM (93.75\%).
With only one forgery image ($k_f=1$), PLAID still obtains 90.08\%, 90.94\%, 93.86\%, and 95.33\%, and the performance increases steadily with more forgery images. With DINOv2 ViT-L/14, the AUROC with $k_f=1$ is already higher than the 8-shot average AUROC of every baseline.
}

\begin{table*}[!t]
    \centering
    \caption{Performance of PLAID with different numbers of support images. AUROC (\%) and EER (\%) are averaged over the 8 datasets (5 runs each). $k_f$ is the number of forgery images. If fewer images of a class are available than specified (\eg, 5 genuine images for the fingerprint datasets), all of them are used. $^\dagger$ denotes the default setting.}\label{tab:num_support}
    \footnotesize
    \fitwidth{%
        \begin{tabular}{|c|c|cccc|cccc|}
        \hline
        \multirow{2}{*}{Support images} & \multirow{2}{*}{Number} & \multicolumn{4}{c|}{AUROC $\uparrow$} & \multicolumn{4}{c|}{EER $\downarrow$} \\
         & & R18 & R152 & ViT & DINOv2 & R18 & R152 & ViT & DINOv2 \\
        \hline
        \multirow{4}{*}{$k$ genuine + $k$ forgery} & $k=1$ & 84.72 & 86.23 & 88.28 & 87.97 & 20.50 & 19.12 & 16.17 & 16.67 \\
          & $k=2$ & 90.16 & 91.78 & 92.56 & 92.89 & 14.89 & 12.76 & 11.07 & 10.94 \\
          & $k=4$ & 94.29 & 95.57 & 95.78 & 96.39 & 9.93 & 8.19 & 7.10 & 6.39 \\
          & $k=8$$^\dagger$ & 96.34 & 97.49 & 97.65 & 98.35 & 7.24 & 5.54 & 4.53 & 3.51 \\
        \hline
        \multirow{4}{*}{8 genuine + $k_f$ forgery} & $k_f=1$ & 90.08 & 90.94 & 93.86 & 95.33 & 14.79 & 13.99 & 10.21 & 8.42 \\
          & $k_f=2$ & 93.09 & 94.43 & 96.06 & 96.88 & 11.42 & 9.63 & 6.94 & 6.11 \\
          & $k_f=4$ & 95.13 & 96.31 & 97.14 & 97.74 & 8.76 & 7.14 & 5.46 & 4.52 \\
          & $k_f=8$$^\dagger$ & 96.34 & 97.49 & 97.65 & 98.35 & 7.24 & 5.54 & 4.53 & 3.51 \\
        \hline
    \end{tabular}}
\end{table*}

\begin{table*}[!t]
    \centering
    \caption{Performance of PLAID with different sources of negative support images, tested against forgeries and random impostors. AUROC (\%) and EER (\%) are averaged over the 8 datasets (5 runs each). Each identity has 8 genuine support images (5 for the fingerprint datasets). $^\dagger$ denotes the default setting.}\label{tab:negative_source}
    \fitwidth{
        \begin{tabular}{|c|l|cccc|cccc|}
        \hline
         & \multirow{2}{*}{Negative support images} & \multicolumn{4}{c|}{Tested against forgeries} & \multicolumn{4}{c|}{Tested against random impostors} \\
         & & R18 & R152 & ViT & DINOv2 & R18 & R152 & ViT & DINOv2 \\
        \hline
        \multirow{6}{*}{AUROC $\uparrow$} & None (variant (b)) & 88.55 & 90.64 & 94.75 & 95.64 & 89.34 & 90.17 & 95.60 & 95.14 \\
          & Own forgeries$^\dagger$ & \textbf{96.34} & \textbf{97.49} & \textbf{97.65} & 98.35 & 88.47 & 89.66 & 90.24 & 92.11 \\
          & Others' forgeries & 92.24 & 93.93 & 96.04 & 97.41 & 93.52 & 94.61 & 96.45 & 96.27 \\
          & Others' genuine & 89.35 & 90.54 & 92.28 & 94.81 & 93.36 & 94.62 & 96.83 & 96.77 \\
          & Own forgeries + others' genuine & 94.82 & 96.45 & 97.48 & \textbf{98.45} & 93.06 & 94.25 & 95.92 & 96.40 \\
          & Others' forgeries + others' genuine & 91.52 & 93.26 & 95.30 & 97.06 & \textbf{94.10} & \textbf{95.20} & \textbf{97.23} & \textbf{97.28} \\
        \hline
        \multirow{6}{*}{EER $\downarrow$} & None (variant (b)) & 16.01 & 14.38 & 9.79 & 8.75 & 16.22 & 15.62 & 9.25 & 9.53 \\
          & Own forgeries$^\dagger$ & \textbf{7.24} & \textbf{5.54} & \textbf{4.53} & \textbf{3.51} & 17.33 & 15.89 & 16.06 & 13.80 \\
          & Others' forgeries & 12.22 & 10.21 & 7.89 & 5.79 & 11.04 & 9.76 & 7.81 & 8.04 \\
          & Others' genuine & 15.75 & 14.42 & 13.03 & 9.55 & 11.17 & 9.47 & 7.18 & 7.34 \\
          & Own forgeries + others' genuine & 9.02 & 6.96 & 5.21 & 3.60 & 11.70 & 10.33 & 9.11 & 8.05 \\
          & Others' forgeries + others' genuine & 13.29 & 11.07 & 8.98 & 6.42 & \textbf{10.21} & \textbf{8.90} & \textbf{6.60} & \textbf{6.38} \\
        \hline
    \end{tabular}}
\end{table*}

{
\textbf{Source of negative support images and random impostors.} In some applications, no forgery of the enrolled identity is available. Moreover, an impostor may present his or her own signature or fingerprint instead of a forgery, which is called a random impostor. We therefore take negative support images from other identities and also test PLAID against random impostors.
In Table~\ref{tab:negative_source}, ``others' forgeries'' and ``others' genuine'' each denote 8 images from 8 randomly selected training identities (one image each). The rows ``None'' and ``Own forgeries'' do not use any image of the training identities.
In the random impostor test, the genuine test images of each identity are evaluated against one randomly selected genuine test image of each of the other test identities in the same dataset (\eg, 10 for CEDAR); for GPDS-Synthetic, 40 of the 199 other test identities are randomly selected.

As shown in Table~\ref{tab:negative_source}, with only the forgeries of other identities, PLAID obtains average AUROCs of 92.24\%, 93.93\%, 96.04\%, and 97.41\% against forgeries with ResNet-18, ResNet-152, ViT-base, and DINOv2 ViT-L/14, which are higher than those of all baselines in Section~\ref{sec:comparison_sota} except Bayes-PFL (93.68\%) and AnomalyVFM (93.75\%); with ResNet-152, ViT-base, and DINOv2 ViT-L/14, they are also higher than those of Bayes-PFL and AnomalyVFM. PLAID is therefore applicable when no forgery of the enrolled identity is available.
For random impostors, adding the genuine images of other identities to the negative support set improves the average AUROC by 4.59, 4.59, 5.68, and 4.29 points and reduces the average EER to 11.70\%, 10.33\%, 9.11\%, and 8.05\%, while the average AUROC against forgeries decreases by 1.52, 1.04, and 0.17 points with ResNet-18, ResNet-152, and ViT-base and increases by 0.10 points with DINOv2 ViT-L/14.
In the same test, variant (a) in Table~\ref{tab:component_ablation}, which uses global features, obtains average AUROCs of only 74.52\%, 75.19\%, 77.45\%, and 77.04\%, compared with 88.47\%, 89.66\%, 90.24\%, and 92.11\% for PLAID with the same support images.

Table~\ref{tab:impostor_comparison} compares PLAID with the 12 baselines of Section~\ref{sec:comparison_sota} in the same test. ResNet-FT, the CLIP-based baselines, MambaAD, Bayes-PFL, InvAD, and AnomalyVFM classify an image as genuine or forged without modeling the claimed identity, and they obtain average AUROCs of 49.91--50.35\% and average EERs of 49.55--50.16\%, that is, they cannot reject random impostors. Siamese-FT, PaDiM, RegAD, and SubspaceAD compare the test image with the support images of the claimed identity and obtain average AUROCs of 77.36--82.00\% and average EERs of 24.23--27.61\%. With the default negative support images, PLAID obtains average AUROCs of 88.47\%, 89.66\%, 90.24\%, and 92.11\% and average EERs of 17.33\%, 15.89\%, 16.06\%, and 13.80\% with ResNet-18, ResNet-152, ViT-base, and DINOv2 ViT-L/14, which are better than those of all baselines.
}

\begin{table*}[!t]
    \centering
    \caption{Comparison against random impostors under the 8-shot setting. AUROC (\%) is reported for each dataset and averaged over the 8 datasets; the EER (\%) is averaged over the 8 datasets. All values are averaged over 5 runs. PLAID uses the default negative support images (own forgeries). The best and second-best results are in bold and underlined, respectively.}\label{tab:impostor_comparison}
    \footnotesize
    \setlength{\tabcolsep}{2pt}
    \fitwidth{%
    \begin{tabular}{|l|c|cccccccc|c|c|}
        \hline
        \multirow{2}{*}{Method} & \multirow{2}{*}{Backbone} & \multicolumn{8}{c|}{AUROC $\uparrow$} & \multicolumn{2}{c|}{Average} \\
         & & CEDAR & GPDS-150 & Bengali & Hindi & \begin{tabular}[c]{@{}c@{}}GPDS-\\Synthetic\end{tabular} & \begin{tabular}[c]{@{}c@{}}Digital\\Persona\end{tabular} & \begin{tabular}[c]{@{}c@{}}Green\\Bit\end{tabular} & Biometrika & AUROC $\uparrow$ & EER $\downarrow$ \\
        \hline
        ResNet-FT & ResNet-18 & 49.58 & 50.53 & 50.30 & 49.99 & 50.11 & 50.93 & 49.83 & 50.30 & 50.19 & 49.68 \\
        Siamese-FT & ResNet-18 & 85.64 & 69.70 & 80.50 & 79.08 & 79.98 & 74.62 & 68.15 & 81.22 & 77.36 & 27.61 \\
        \hline
        CLIP-linear & ViT-B/32 & 52.00 & 49.77 & 50.35 & 50.40 & 50.04 & 50.06 & 50.02 & 49.77 & 50.30 & 49.81 \\
        CoOp & ViT-B/32 & 51.74 & 49.68 & 50.62 & 50.29 & 50.02 & 50.42 & 50.17 & 49.88 & 50.35 & 49.78 \\
        Cross-Modal & ViT-B/32 & 52.21 & 49.52 & 50.19 & 50.21 & 50.09 & 50.10 & 50.20 & 49.49 & 50.25 & 49.72 \\
        \hline
        PaDiM & ResNet-18 & 86.05 & 91.25 & 89.29 & 85.30 & 88.01 & 79.22 & 69.29 & 65.51 & 81.74 & 24.96 \\
        RegAD & ResNet-18 & 87.67 & 91.91 & 90.12 & 85.76 & 91.63 & 79.71 & 68.12 & 61.06 & 82.00 & 24.23 \\
        MambaAD & MambaAD & 49.11 & 50.16 & 50.27 & 49.97 & 49.99 & 49.99 & 49.45 & 50.36 & 49.91 & 49.55 \\
        Bayes-PFL & ViT-L/14-336 & 50.56 & 49.72 & 49.95 & 50.03 & 50.14 & 50.23 & 49.82 & 49.98 & 50.05 & 49.91 \\
        InvAD & Wide-ResNet-50 & 49.61 & 50.05 & 50.33 & 50.33 & 50.07 & 50.37 & 49.83 & 49.82 & 50.05 & 49.63 \\
        SubspaceAD & DINOv2 ViT-L/14 & 82.26 & 64.53 & 65.80 & 61.08 & 76.36 & \textbf{91.11} & \underline{91.50} & \textbf{92.71} & 78.17 & 26.00 \\
        AnomalyVFM & DINOv2 ViT-L/14 & 50.38 & 49.88 & 50.43 & 50.31 & 50.09 & 50.78 & 49.12 & 49.32 & 50.04 & 50.16 \\
        \hline
        \multirow{4}{*}{PLAID} & ResNet-18 & 91.52 & \underline{96.55} & 91.32 & 85.12 & \underline{98.15} & 75.70 & 87.95 & 81.46 & 88.47 & 17.33 \\
         & ResNet-152 & 93.70 & \textbf{97.66} & 91.72 & 85.61 & \textbf{98.62} & 77.54 & 88.70 & 83.70 & 89.66 & \underline{15.89} \\
         & ViT-base & \underline{97.79} & 89.05 & \underline{95.39} & \underline{92.30} & 92.50 & \underline{83.39} & 86.36 & 85.15 & \underline{90.24} & 16.06 \\
         & DINOv2 ViT-L/14 & \textbf{98.16} & 91.74 & \textbf{96.51} & \textbf{93.43} & 95.27 & 83.05 & \textbf{91.52} & \underline{87.23} & \textbf{92.11} & \textbf{13.80} \\
        \hline
    \end{tabular}}
\end{table*}

\subsection{Comparison to the state-of-the-art methods}\label{sec:comparison_sota}

\begin{table*}[!t]
    \centering
    \caption{Comparisons (from top to bottom) across five handwritten signature datasets and three fingerprint datasets using 8-shot support images. Fingerprint identities have only 5 genuine and 6--8 forgery support images. The best and second-best performance is highlighted in \textbf{bold} and \underline{underline}, respectively.  }
    \footnotesize
    \setlength{\tabcolsep}{2pt}
    \fitwidth{%
    \begin{tabular}{|l|c|ccc|ccc|ccc|ccc|}
        \hline
        \multirow{2}{*}{Method} & \multirow{2}{*}{Backbone} & \multicolumn{3}{c|}{CEDAR} & \multicolumn{3}{c|}{GPDS-150} & \multicolumn{3}{c|}{Bengali} & \multicolumn{3}{c|}{Hindi} \\
         &  & \begin{tabular}[c]{@{}c@{}}AUROC\\(\%)\end{tabular} & \begin{tabular}[c]{@{}c@{}}F1-max\\(\%)\end{tabular} & \begin{tabular}[c]{@{}c@{}}ACC-max\\(\%)\end{tabular} & \begin{tabular}[c]{@{}c@{}}AUROC\\(\%)\end{tabular} & \begin{tabular}[c]{@{}c@{}}F1-max\\(\%)\end{tabular} & \begin{tabular}[c]{@{}c@{}}ACC-max\\(\%)\end{tabular} & \begin{tabular}[c]{@{}c@{}}AUROC\\(\%)\end{tabular} & \begin{tabular}[c]{@{}c@{}}F1-max\\(\%)\end{tabular} & \begin{tabular}[c]{@{}c@{}}ACC-max\\(\%)\end{tabular} & \begin{tabular}[c]{@{}c@{}}AUROC\\(\%)\end{tabular} & \begin{tabular}[c]{@{}c@{}}F1-max\\(\%)\end{tabular} & \begin{tabular}[c]{@{}c@{}}ACC-max\\(\%)\end{tabular} \\
        \hline
        ResNet-FT~\cite{He_2016_CVPR} & ResNet-18 & 81.93{\scriptsize$\pm$4.70} & 86.07{\scriptsize$\pm$2.75} & 82.73{\scriptsize$\pm$3.65} & 79.38{\scriptsize$\pm$3.38} & 78.40{\scriptsize$\pm$2.71} & 79.80{\scriptsize$\pm$2.09} & 68.32{\scriptsize$\pm$5.40} & 83.54{\scriptsize$\pm$1.25} & 76.63{\scriptsize$\pm$2.31} & 70.11{\scriptsize$\pm$13.61} & 83.57{\scriptsize$\pm$5.26} & 76.76{\scriptsize$\pm$8.14} \\
        Siamese-FT~\cite{Siamese1993} & ResNet-18 & 79.53{\scriptsize$\pm$4.26} & 83.45{\scriptsize$\pm$2.39} & 80.08{\scriptsize$\pm$4.09} & 80.90{\scriptsize$\pm$2.75} & 78.86{\scriptsize$\pm$2.13} & 80.03{\scriptsize$\pm$2.62} & 84.51{\scriptsize$\pm$4.71} & 89.74{\scriptsize$\pm$1.96} & 86.56{\scriptsize$\pm$3.00} & 89.60{\scriptsize$\pm$3.86} & 92.05{\scriptsize$\pm$2.91} & 89.77{\scriptsize$\pm$3.77} \\
        \hline
        CLIP-linear~\cite{CLIP} & ViT-B/32 & 86.36{\scriptsize$\pm$0.58} & 87.12{\scriptsize$\pm$0.40} & 85.38{\scriptsize$\pm$0.91} & 84.83{\scriptsize$\pm$0.22} & 82.05{\scriptsize$\pm$0.26} & 82.90{\scriptsize$\pm$0.22} & 83.16{\scriptsize$\pm$0.44} & 87.87{\scriptsize$\pm$0.33} & 83.93{\scriptsize$\pm$0.42} & 95.52{\scriptsize$\pm$0.11} & 95.08{\scriptsize$\pm$0.16} & 93.98{\scriptsize$\pm$0.12} \\
        CoOp~\cite{zhou2022coop} & ViT-B/32 & 86.07{\scriptsize$\pm$0.53} & 86.68{\scriptsize$\pm$0.29} & 84.47{\scriptsize$\pm$0.80} & 87.17{\scriptsize$\pm$0.36} & 83.18{\scriptsize$\pm$0.31} & 84.80{\scriptsize$\pm$0.62} & 83.43{\scriptsize$\pm$0.86} & 86.95{\scriptsize$\pm$0.73} & 82.74{\scriptsize$\pm$0.82} & 94.10{\scriptsize$\pm$0.66} & 93.43{\scriptsize$\pm$0.31} & 91.94{\scriptsize$\pm$0.43} \\
        Cross-Modal~\cite{Lin_2023_CVPR} & ViT-B/32 & 82.55{\scriptsize$\pm$1.46} & 84.60{\scriptsize$\pm$0.74} & 82.12{\scriptsize$\pm$1.30} & 89.11{\scriptsize$\pm$0.49} & 85.45{\scriptsize$\pm$0.51} & 86.67{\scriptsize$\pm$0.37} & 79.03{\scriptsize$\pm$1.22} & 85.00{\scriptsize$\pm$0.40} & 79.56{\scriptsize$\pm$0.55} & 90.99{\scriptsize$\pm$0.21} & 91.56{\scriptsize$\pm$0.22} & 89.51{\scriptsize$\pm$0.27} \\
        \hline
        PaDiM~\cite{padim} & ResNet-18 & 86.36{\scriptsize$\pm$1.79} & 86.95{\scriptsize$\pm$0.80} & 84.81{\scriptsize$\pm$1.29} & 89.98{\scriptsize$\pm$0.80} & 85.46{\scriptsize$\pm$1.22} & 87.45{\scriptsize$\pm$1.21} & 87.03{\scriptsize$\pm$1.20} & 90.19{\scriptsize$\pm$0.63} & 87.37{\scriptsize$\pm$0.87} & 87.73{\scriptsize$\pm$0.70} & 90.16{\scriptsize$\pm$0.38} & 87.55{\scriptsize$\pm$0.56} \\
        RegAD~\cite{regad} & ResNet-18 & 84.28{\scriptsize$\pm$1.50} & 85.95{\scriptsize$\pm$0.61} & 83.79{\scriptsize$\pm$0.86} & 91.58{\scriptsize$\pm$0.66} & 87.08{\scriptsize$\pm$0.67} & 88.87{\scriptsize$\pm$0.58} & 85.00{\scriptsize$\pm$1.06} & 89.32{\scriptsize$\pm$0.34} & 86.33{\scriptsize$\pm$0.51} & 88.43{\scriptsize$\pm$0.90} & 90.64{\scriptsize$\pm$0.59} & 88.24{\scriptsize$\pm$0.70} \\
        MambaAD~\cite{he2024mambaad} & MambaAD & 69.96{\scriptsize$\pm$1.06} & 77.34{\scriptsize$\pm$0.52} & 72.05{\scriptsize$\pm$1.08} & 73.61{\scriptsize$\pm$2.23} & 73.30{\scriptsize$\pm$1.74} & 73.80{\scriptsize$\pm$2.28} & 90.19{\scriptsize$\pm$2.35} & 91.14{\scriptsize$\pm$1.67} & 88.93{\scriptsize$\pm$2.06} & 82.13{\scriptsize$\pm$5.48} & 86.88{\scriptsize$\pm$2.77} & 82.92{\scriptsize$\pm$3.85} \\
        Bayes-PFL~\cite{Qu_2025_CVPR} & ViT-L/14-336 & 98.79{\scriptsize$\pm$0.21} & 97.80{\scriptsize$\pm$0.69} & 97.73{\scriptsize$\pm$0.71} & 89.60{\scriptsize$\pm$0.37} & 86.81{\scriptsize$\pm$0.20} & 88.50{\scriptsize$\pm$0.53} & 93.11{\scriptsize$\pm$0.74} & 93.38{\scriptsize$\pm$0.44} & 91.93{\scriptsize$\pm$0.53} & 97.70{\scriptsize$\pm$0.81} & 96.96{\scriptsize$\pm$0.79} & 96.50{\scriptsize$\pm$0.91} \\
        InvAD~\cite{InvAD} & Wide-ResNet-50 & 44.39{\scriptsize$\pm$1.41} & 69.54{\scriptsize$\pm$0.29} & 56.06{\scriptsize$\pm$0.38} & 61.92{\scriptsize$\pm$0.52} & 66.84{\scriptsize$\pm$0.32} & 63.50{\scriptsize$\pm$0.75} & 72.45{\scriptsize$\pm$0.81} & 82.93{\scriptsize$\pm$0.22} & 76.78{\scriptsize$\pm$0.53} & 60.91{\scriptsize$\pm$1.41} & 79.28{\scriptsize$\pm$0.19} & 69.95{\scriptsize$\pm$0.39} \\
        SubspaceAD~\cite{Lendering_2026_CVPR} & DINOv2 ViT-L/14 & 80.43{\scriptsize$\pm$1.54} & 84.56{\scriptsize$\pm$0.80} & 79.85{\scriptsize$\pm$1.24} & 47.49{\scriptsize$\pm$0.79} & 61.93{\scriptsize$\pm$0.60} & 52.13{\scriptsize$\pm$1.32} & 89.01{\scriptsize$\pm$0.43} & 91.02{\scriptsize$\pm$0.52} & 88.26{\scriptsize$\pm$0.64} & 75.61{\scriptsize$\pm$0.79} & 85.03{\scriptsize$\pm$0.47} & 79.58{\scriptsize$\pm$0.81} \\
        AnomalyVFM~\cite{Fucka_2026_CVPR} & DINOv2 ViT-L/14 & \textbf{100.00}{\scriptsize$\pm$0.00} & \textbf{100.00}{\scriptsize$\pm$0.00} & \textbf{100.00}{\scriptsize$\pm$0.00} & 95.16{\scriptsize$\pm$1.33} & 92.74{\scriptsize$\pm$1.24} & 93.50{\scriptsize$\pm$1.49} & 94.22{\scriptsize$\pm$0.59} & 96.33{\scriptsize$\pm$0.54} & 95.04{\scriptsize$\pm$0.75} & 95.02{\scriptsize$\pm$1.85} & 96.44{\scriptsize$\pm$1.09} & 95.28{\scriptsize$\pm$1.60} \\
        \hline
        \multirow{4}{*}{PLAID} & ResNet-18 & 98.83{\scriptsize$\pm$0.35} & 97.86{\scriptsize$\pm$0.29} & 97.73{\scriptsize$\pm$0.38} & \underline{97.88}{\scriptsize$\pm$0.23} & \underline{95.40}{\scriptsize$\pm$0.41} & \underline{96.27}{\scriptsize$\pm$0.35} & 98.77{\scriptsize$\pm$0.42} & 97.60{\scriptsize$\pm$0.38} & 97.26{\scriptsize$\pm$0.42} & 99.57{\scriptsize$\pm$0.16} & 98.96{\scriptsize$\pm$0.42} & 98.82{\scriptsize$\pm$0.46} \\
         & ResNet-152 & 99.42{\scriptsize$\pm$0.31} & 98.44{\scriptsize$\pm$0.36} & 98.33{\scriptsize$\pm$0.43} & \textbf{98.42}{\scriptsize$\pm$0.11} & \textbf{96.42}{\scriptsize$\pm$0.09} & \textbf{97.10}{\scriptsize$\pm$0.09} & 99.18{\scriptsize$\pm$0.32} & 98.10{\scriptsize$\pm$0.32} & 97.89{\scriptsize$\pm$0.34} & \underline{99.71}{\scriptsize$\pm$0.13} & 99.20{\scriptsize$\pm$0.37} & 99.07{\scriptsize$\pm$0.43} \\
         & ViT-base & 99.74{\scriptsize$\pm$0.17} & 99.17{\scriptsize$\pm$0.49} & 99.17{\scriptsize$\pm$0.49} & 94.58{\scriptsize$\pm$0.62} & 91.24{\scriptsize$\pm$0.68} & 92.47{\scriptsize$\pm$0.98} & \underline{99.96}{\scriptsize$\pm$0.02} & \underline{99.80}{\scriptsize$\pm$0.08} & \underline{99.77}{\scriptsize$\pm$0.09} & 99.70{\scriptsize$\pm$0.06} & \underline{99.35}{\scriptsize$\pm$0.04} & \underline{99.28}{\scriptsize$\pm$0.05} \\
         & DINOv2 ViT-L/14 & \underline{99.90}{\scriptsize$\pm$0.10} & \underline{99.70}{\scriptsize$\pm$0.17} & \underline{99.70}{\scriptsize$\pm$0.17} & 97.18{\scriptsize$\pm$0.27} & 94.31{\scriptsize$\pm$0.49} & 95.10{\scriptsize$\pm$0.45} & \textbf{99.99}{\scriptsize$\pm$0.01} & \textbf{99.97}{\scriptsize$\pm$0.07} & \textbf{99.96}{\scriptsize$\pm$0.08} & \textbf{99.99}{\scriptsize$\pm$0.02} & \textbf{99.96}{\scriptsize$\pm$0.06} & \textbf{99.95}{\scriptsize$\pm$0.06} \\
        \hline
        \hline
        \multirow{2}{*}{Method} & \multirow{2}{*}{Backbone} & \multicolumn{3}{c|}{GPDS-Synthetic} & \multicolumn{3}{c|}{Digital Persona} & \multicolumn{3}{c|}{Green Bit} & \multicolumn{3}{c|}{Biometrika} \\
         &  & \begin{tabular}[c]{@{}c@{}}AUROC\\(\%)\end{tabular} & \begin{tabular}[c]{@{}c@{}}F1-max\\(\%)\end{tabular} & \begin{tabular}[c]{@{}c@{}}ACC-max\\(\%)\end{tabular} & \begin{tabular}[c]{@{}c@{}}AUROC\\(\%)\end{tabular} & \begin{tabular}[c]{@{}c@{}}F1-max\\(\%)\end{tabular} & \begin{tabular}[c]{@{}c@{}}ACC-max\\(\%)\end{tabular} & \begin{tabular}[c]{@{}c@{}}AUROC\\(\%)\end{tabular} & \begin{tabular}[c]{@{}c@{}}F1-max\\(\%)\end{tabular} & \begin{tabular}[c]{@{}c@{}}ACC-max\\(\%)\end{tabular} & \begin{tabular}[c]{@{}c@{}}AUROC\\(\%)\end{tabular} & \begin{tabular}[c]{@{}c@{}}F1-max\\(\%)\end{tabular} & \begin{tabular}[c]{@{}c@{}}ACC-max\\(\%)\end{tabular} \\
        \hline
        ResNet-FT~\cite{He_2016_CVPR} & ResNet-18 & 63.73{\scriptsize$\pm$0.94} & 75.80{\scriptsize$\pm$0.45} & 66.01{\scriptsize$\pm$0.74} & 94.09{\scriptsize$\pm$1.20} & 95.58{\scriptsize$\pm$1.05} & 94.11{\scriptsize$\pm$1.30} & 57.87{\scriptsize$\pm$16.80} & 81.80{\scriptsize$\pm$3.49} & 73.37{\scriptsize$\pm$5.93} & 87.72{\scriptsize$\pm$6.10} & 92.15{\scriptsize$\pm$3.58} & 88.96{\scriptsize$\pm$5.53} \\
        Siamese-FT~\cite{Siamese1993} & ResNet-18 & 70.96{\scriptsize$\pm$1.77} & 78.89{\scriptsize$\pm$0.67} & 71.98{\scriptsize$\pm$1.29} & 89.18{\scriptsize$\pm$5.44} & 92.76{\scriptsize$\pm$1.62} & 90.58{\scriptsize$\pm$2.33} & 96.26{\scriptsize$\pm$2.88} & 96.86{\scriptsize$\pm$2.08} & 95.94{\scriptsize$\pm$2.76} & 97.08{\scriptsize$\pm$0.90} & 97.57{\scriptsize$\pm$0.50} & 96.85{\scriptsize$\pm$0.64} \\
        \hline
        CLIP-linear~\cite{CLIP} & ViT-B/32 & 72.74{\scriptsize$\pm$0.10} & 78.86{\scriptsize$\pm$0.08} & 72.34{\scriptsize$\pm$0.11} & 97.61{\scriptsize$\pm$0.19} & 98.12{\scriptsize$\pm$0.16} & 97.53{\scriptsize$\pm$0.19} & 97.07{\scriptsize$\pm$0.16} & 96.63{\scriptsize$\pm$0.10} & 95.69{\scriptsize$\pm$0.15} & 92.84{\scriptsize$\pm$0.25} & 95.35{\scriptsize$\pm$0.11} & 93.19{\scriptsize$\pm$0.12} \\
        CoOp~\cite{zhou2022coop} & ViT-B/32 & 72.02{\scriptsize$\pm$0.31} & 78.79{\scriptsize$\pm$0.14} & 71.76{\scriptsize$\pm$0.17} & 97.99{\scriptsize$\pm$0.12} & 98.23{\scriptsize$\pm$0.18} & 97.56{\scriptsize$\pm$0.25} & 97.40{\scriptsize$\pm$0.27} & 97.32{\scriptsize$\pm$0.18} & 96.45{\scriptsize$\pm$0.24} & 92.29{\scriptsize$\pm$0.38} & 94.74{\scriptsize$\pm$0.15} & 92.25{\scriptsize$\pm$0.30} \\
        Cross-Modal~\cite{Lin_2023_CVPR} & ViT-B/32 & 68.75{\scriptsize$\pm$0.29} & 77.40{\scriptsize$\pm$0.16} & 69.40{\scriptsize$\pm$0.37} & 98.19{\scriptsize$\pm$0.24} & 98.42{\scriptsize$\pm$0.30} & 97.80{\scriptsize$\pm$0.39} & 98.14{\scriptsize$\pm$0.23} & 98.47{\scriptsize$\pm$0.31} & 97.85{\scriptsize$\pm$0.39} & 90.27{\scriptsize$\pm$1.35} & 93.46{\scriptsize$\pm$0.57} & 90.82{\scriptsize$\pm$1.04} \\
        \hline
        PaDiM~\cite{padim} & ResNet-18 & 82.34{\scriptsize$\pm$0.52} & 84.40{\scriptsize$\pm$0.06} & 80.24{\scriptsize$\pm$0.22} & 70.96{\scriptsize$\pm$2.00} & 84.90{\scriptsize$\pm$0.60} & 78.38{\scriptsize$\pm$0.81} & 87.34{\scriptsize$\pm$0.71} & 93.91{\scriptsize$\pm$0.40} & 90.70{\scriptsize$\pm$0.47} & 83.79{\scriptsize$\pm$1.19} & 91.01{\scriptsize$\pm$0.70} & 86.98{\scriptsize$\pm$1.24} \\
        RegAD~\cite{regad} & ResNet-18 & 84.14{\scriptsize$\pm$0.23} & 85.55{\scriptsize$\pm$0.18} & 82.05{\scriptsize$\pm$0.29} & 76.90{\scriptsize$\pm$0.76} & 86.24{\scriptsize$\pm$0.50} & 80.71{\scriptsize$\pm$1.01} & 82.31{\scriptsize$\pm$0.00} & 93.61{\scriptsize$\pm$0.00} & 89.84{\scriptsize$\pm$0.00} & 85.74{\scriptsize$\pm$1.66} & 91.41{\scriptsize$\pm$0.56} & 87.63{\scriptsize$\pm$1.09} \\
        MambaAD~\cite{he2024mambaad} & MambaAD & 58.11{\scriptsize$\pm$0.35} & 74.91{\scriptsize$\pm$0.19} & 63.96{\scriptsize$\pm$0.32} & 94.76{\scriptsize$\pm$0.67} & 95.90{\scriptsize$\pm$0.43} & 94.55{\scriptsize$\pm$0.55} & 98.78{\scriptsize$\pm$0.19} & 99.00{\scriptsize$\pm$0.22} & 98.61{\scriptsize$\pm$0.29} & 97.06{\scriptsize$\pm$0.53} & 96.92{\scriptsize$\pm$0.18} & 96.12{\scriptsize$\pm$0.15} \\
        Bayes-PFL~\cite{Qu_2025_CVPR} & ViT-L/14-336 & 73.36{\scriptsize$\pm$0.37} & 79.25{\scriptsize$\pm$0.17} & 72.63{\scriptsize$\pm$0.28} & 98.33{\scriptsize$\pm$0.32} & 98.12{\scriptsize$\pm$0.20} & 97.46{\scriptsize$\pm$0.25} & 99.56{\scriptsize$\pm$0.25} & 99.52{\scriptsize$\pm$0.23} & 99.40{\scriptsize$\pm$0.30} & 98.96{\scriptsize$\pm$0.42} & 98.88{\scriptsize$\pm$0.28} & 98.52{\scriptsize$\pm$0.37} \\
        InvAD~\cite{InvAD} & Wide-ResNet-50 & 58.74{\scriptsize$\pm$0.49} & 75.06{\scriptsize$\pm$0.10} & 64.54{\scriptsize$\pm$0.14} & 89.14{\scriptsize$\pm$0.63} & 91.76{\scriptsize$\pm$0.46} & 88.98{\scriptsize$\pm$0.58} & 98.12{\scriptsize$\pm$0.38} & 98.37{\scriptsize$\pm$0.47} & 97.72{\scriptsize$\pm$0.63} & 94.69{\scriptsize$\pm$0.46} & 96.02{\scriptsize$\pm$0.36} & 94.41{\scriptsize$\pm$0.46} \\
        SubspaceAD~\cite{Lendering_2026_CVPR} & DINOv2 ViT-L/14 & 61.42{\scriptsize$\pm$0.24} & 75.60{\scriptsize$\pm$0.15} & 65.65{\scriptsize$\pm$0.28} & 95.68{\scriptsize$\pm$0.32} & 96.34{\scriptsize$\pm$0.22} & 95.22{\scriptsize$\pm$0.40} & 99.09{\scriptsize$\pm$0.25} & 99.04{\scriptsize$\pm$0.27} & 98.74{\scriptsize$\pm$0.37} & 99.09{\scriptsize$\pm$0.08} & 99.15{\scriptsize$\pm$0.09} & 98.96{\scriptsize$\pm$0.12} \\
        AnomalyVFM~\cite{Fucka_2026_CVPR} & DINOv2 ViT-L/14 & 67.67{\scriptsize$\pm$1.39} & 77.39{\scriptsize$\pm$0.46} & 69.00{\scriptsize$\pm$0.92} & \textbf{99.82}{\scriptsize$\pm$0.18} & \textbf{99.73}{\scriptsize$\pm$0.28} & \textbf{99.64}{\scriptsize$\pm$0.36} & 99.54{\scriptsize$\pm$0.21} & 99.43{\scriptsize$\pm$0.13} & 99.29{\scriptsize$\pm$0.15} & 98.60{\scriptsize$\pm$0.78} & 98.52{\scriptsize$\pm$0.94} & 98.01{\scriptsize$\pm$1.30} \\
        \hline
        \multirow{4}{*}{PLAID} & ResNet-18 & \underline{93.55}{\scriptsize$\pm$0.18} & \underline{91.89}{\scriptsize$\pm$0.19} & \underline{90.53}{\scriptsize$\pm$0.28} & 90.22{\scriptsize$\pm$0.43} & 92.99{\scriptsize$\pm$0.24} & 89.87{\scriptsize$\pm$0.30} & 99.74{\scriptsize$\pm$0.00} & 99.57{\scriptsize$\pm$0.00} & 99.45{\scriptsize$\pm$0.00} & 92.13{\scriptsize$\pm$0.78} & 93.31{\scriptsize$\pm$0.47} & 90.89{\scriptsize$\pm$0.71} \\
         & ResNet-152 & \textbf{94.55}{\scriptsize$\pm$0.11} & \textbf{92.80}{\scriptsize$\pm$0.24} & \textbf{91.67}{\scriptsize$\pm$0.30} & 93.19{\scriptsize$\pm$0.36} & 94.56{\scriptsize$\pm$0.16} & 92.38{\scriptsize$\pm$0.23} & \underline{99.86}{\scriptsize$\pm$0.05} & \underline{99.78}{\scriptsize$\pm$0.01} & \underline{99.73}{\scriptsize$\pm$0.00} & 95.56{\scriptsize$\pm$0.37} & 96.03{\scriptsize$\pm$0.32} & 94.69{\scriptsize$\pm$0.45} \\
         & ViT-base & 88.24{\scriptsize$\pm$0.44} & 88.10{\scriptsize$\pm$0.35} & 85.52{\scriptsize$\pm$0.43} & \underline{99.30}{\scriptsize$\pm$0.08} & \underline{99.31}{\scriptsize$\pm$0.09} & \underline{99.01}{\scriptsize$\pm$0.15} & \textbf{100.00}{\scriptsize$\pm$0.00} & \textbf{100.00}{\scriptsize$\pm$0.00} & \textbf{100.00}{\scriptsize$\pm$0.00} & \textbf{99.68}{\scriptsize$\pm$0.07} & \underline{99.43}{\scriptsize$\pm$0.17} & \underline{99.23}{\scriptsize$\pm$0.23} \\
         & DINOv2 ViT-L/14 & 91.83{\scriptsize$\pm$0.12} & 90.75{\scriptsize$\pm$0.27} & 88.90{\scriptsize$\pm$0.32} & 98.27{\scriptsize$\pm$0.23} & 98.49{\scriptsize$\pm$0.12} & 98.00{\scriptsize$\pm$0.19} & \textbf{100.00}{\scriptsize$\pm$0.00} & \textbf{100.00}{\scriptsize$\pm$0.00} & \textbf{100.00}{\scriptsize$\pm$0.00} & \underline{99.62}{\scriptsize$\pm$0.10} & \textbf{99.60}{\scriptsize$\pm$0.00} & \textbf{99.45}{\scriptsize$\pm$0.00} \\
        \hline
    \end{tabular}}
    \label{tab:AUROC_comparison_signature}
\end{table*}

Table~\ref{tab:AUROC_comparison_signature} shows comparisons performed on $8$ benchmark datasets using 8-shot support images, covering five handwritten signature and three fingerprint verification datasets.

As summarized in Table~\ref{tab:AUROC_comparison_signature}, the competing methods demonstrate varying degrees of effectiveness across the evaluated domains. Supervised baselines, including ResNet-FT~\cite{He_2016_CVPR} and Siamese-FT~\cite{Siamese1993}, generally plateau at lower AUROC levels on challenging handwriting datasets (\eg, between 68.32\% and 89.60\% on Bengali and Hindi).  These methods still struggle with the high intra-class variability characteristic of few-shot target profiles.

CLIP-based methods, such as CLIP-linear~\cite{CLIP} and CoOp~\cite{zhou2022coop}, showed strong generalization capabilities due to their large-scale pretraining on vision-language datasets.
CoOp, in particular, achieved impressive results. For example, it reached an AUROC of 94.10\% on the Hindi dataset.
However, since they primarily rely on global features, they lack mechanisms for modeling local spatial relationships and patch-level distributions.

Anomaly detection (AD) approaches, such as RegAD~\cite{regad},  MambaAD~\cite{he2024mambaad}, and InvAD~\cite{InvAD}, performed well on datasets with patch-level anomaly detection requirements.
MambaAD and InvAD achieved AUROC scores of 89.14--98.78\% on the three fingerprint datasets but 44.39--90.19\% on the signature datasets, and RegAD reached at most 91.58\%.
Bayes-PFL achieved an average AUROC of 93.68\%, ranging from 73.36\% on GPDS-Synthetic to 99.56\% on Green Bit.
Of the two recent AD methods, SubspaceAD achieved AUROC scores of 95.68--99.09\% on the fingerprint datasets but only 47.49--89.01\% on the signature datasets, and AnomalyVFM achieved an average AUROC of 93.75\%, ranging from 67.67\% on GPDS-Synthetic to 100.00\% on CEDAR.
However, the AD methods model either only the genuine images of the claimed identity (PaDiM, RegAD, and SubspaceAD) or no identity at all (MambaAD, Bayes-PFL, InvAD, and AnomalyVFM), and the latter cannot reject random impostors (Table~\ref{tab:impostor_comparison}).

In contrast, our proposed method, PLAID, consistently outperformed SOTA methods across most of the evaluation metrics and datasets.
With each of the four backbones, PLAID achieved a higher average AUROC than every baseline (at least 96.3\% vs.\ 93.75\% for AnomalyVFM, the best baseline) and a higher AUROC than every baseline on at least five of the eight datasets. With DINOv2 ViT-L/14, the same backbone as SubspaceAD and AnomalyVFM, PLAID achieved the highest average AUROC in Table~\ref{tab:AUROC_comparison_signature} (98.35\%) and a higher AUROC than every baseline on six of the eight datasets. AnomalyVFM was higher on CEDAR and Digital Persona (100.00\% and 99.82\% vs.\ 99.90\% and 98.27\%), and Bayes-PFL was higher on Digital Persona (98.33\%). With ResNet-152, PLAID achieved the highest AUROC on GPDS-150 (98.42\%) and GPDS-Synthetic (94.55\%).
These results demonstrate PLAID’s robustness and adaptability across diverse biometric modalities and challenging verification scenarios.
By leveraging Linear Discriminant Analysis (LDA)~\cite{Zhao2024} at the patch level in latent space, PLAID maximizes inter-class separability while minimizing intra-class variance, ensuring robust feature discrimination.

\begin{table*}[!t]
    \centering
    \caption{Comparison of EER (\%) on the 8 datasets under the 8-shot setting (5 runs each). Lower is better. The best and second-best performance are highlighted in bold and underlined, respectively.}\label{tab:eer}
    \footnotesize
    \setlength{\tabcolsep}{2pt}
    \fitwidth{%
    \begin{tabular}{|l|c|ccccc|}
        \hline
        Method & Backbone & CEDAR & GPDS-150 & Bengali & Hindi & GPDS-Synthetic \\
        \hline
        ResNet-FT~\cite{He_2016_CVPR} & ResNet-18 & 22.88{\scriptsize$\pm$5.20} & 27.17{\scriptsize$\pm$2.93} & 33.13{\scriptsize$\pm$3.54} & 32.81{\scriptsize$\pm$12.31} & 39.80{\scriptsize$\pm$1.12} \\
        Siamese-FT~\cite{Siamese1993} & ResNet-18 & 23.94{\scriptsize$\pm$4.14} & 25.69{\scriptsize$\pm$2.51} & 19.67{\scriptsize$\pm$3.56} & 14.19{\scriptsize$\pm$4.75} & 34.36{\scriptsize$\pm$1.67} \\
        \hline
        CLIP-linear~\cite{CLIP} & ViT-B/32 & 20.15{\scriptsize$\pm$1.27} & 22.42{\scriptsize$\pm$0.82} & 22.50{\scriptsize$\pm$0.87} & 9.35{\scriptsize$\pm$0.31} & 32.59{\scriptsize$\pm$0.26} \\
        CoOp~\cite{zhou2022coop} & ViT-B/32 & 20.00{\scriptsize$\pm$1.74} & 19.97{\scriptsize$\pm$0.84} & 23.95{\scriptsize$\pm$1.27} & 11.81{\scriptsize$\pm$1.27} & 32.97{\scriptsize$\pm$0.30} \\
        Cross-Modal~\cite{Lin_2023_CVPR} & ViT-B/32 & 24.70{\scriptsize$\pm$1.38} & 17.61{\scriptsize$\pm$1.02} & 25.82{\scriptsize$\pm$1.49} & 14.50{\scriptsize$\pm$0.69} & 35.85{\scriptsize$\pm$0.20} \\
        \hline
        PaDiM~\cite{padim} & ResNet-18 & 20.61{\scriptsize$\pm$1.46} & 18.00{\scriptsize$\pm$1.37} & 20.88{\scriptsize$\pm$2.34} & 17.26{\scriptsize$\pm$3.45} & 24.96{\scriptsize$\pm$0.27} \\
        RegAD~\cite{regad} & ResNet-18 & 21.36{\scriptsize$\pm$1.46} & 16.00{\scriptsize$\pm$0.92} & 21.55{\scriptsize$\pm$1.06} & 17.10{\scriptsize$\pm$1.00} & 23.28{\scriptsize$\pm$0.24} \\
        MambaAD~\cite{he2024mambaad} & MambaAD & 32.88{\scriptsize$\pm$1.02} & 31.31{\scriptsize$\pm$2.83} & 15.57{\scriptsize$\pm$2.87} & 22.98{\scriptsize$\pm$5.10} & 43.81{\scriptsize$\pm$0.41} \\
        Bayes-PFL~\cite{Qu_2025_CVPR} & ViT-L/14-336 & 3.48{\scriptsize$\pm$0.86} & 16.78{\scriptsize$\pm$0.23} & 11.58{\scriptsize$\pm$0.84} & 5.20{\scriptsize$\pm$1.41} & 32.39{\scriptsize$\pm$0.34} \\
        InvAD~\cite{InvAD} & Wide-ResNet-50 & 53.64{\scriptsize$\pm$0.34} & 40.33{\scriptsize$\pm$1.14} & 31.83{\scriptsize$\pm$1.18} & 40.24{\scriptsize$\pm$1.17} & 43.04{\scriptsize$\pm$0.29} \\
        SubspaceAD~\cite{Lendering_2026_CVPR} & DINOv2 ViT-L/14 & 23.48{\scriptsize$\pm$1.52} & 51.83{\scriptsize$\pm$0.57} & 15.97{\scriptsize$\pm$0.48} & 28.23{\scriptsize$\pm$0.75} & 41.85{\scriptsize$\pm$0.35} \\
        AnomalyVFM~\cite{Fucka_2026_CVPR} & DINOv2 ViT-L/14 & \textbf{0.00}{\scriptsize$\pm$0.00} & 9.31{\scriptsize$\pm$1.43} & 7.35{\scriptsize$\pm$0.87} & 6.48{\scriptsize$\pm$2.42} & 36.47{\scriptsize$\pm$1.05} \\
        \hline
        \multirow{4}{*}{PLAID} & ResNet-18 & 3.33{\scriptsize$\pm$0.68} & \underline{6.00}{\scriptsize$\pm$0.51} & 3.87{\scriptsize$\pm$0.61} & 2.14{\scriptsize$\pm$0.71} & \underline{13.23}{\scriptsize$\pm$0.70} \\
          & ResNet-152 & 2.42{\scriptsize$\pm$0.34} & \textbf{5.03}{\scriptsize$\pm$0.33} & 3.13{\scriptsize$\pm$0.47} & 1.56{\scriptsize$\pm$0.68} & \textbf{11.81}{\scriptsize$\pm$0.41} \\
          & ViT-base & 0.76{\scriptsize$\pm$0.00} & 11.39{\scriptsize$\pm$0.64} & \underline{0.37}{\scriptsize$\pm$0.38} & \underline{1.22}{\scriptsize$\pm$0.38} & 19.62{\scriptsize$\pm$0.36} \\
          & DINOv2 ViT-L/14 & \underline{0.61}{\scriptsize$\pm$0.34} & 7.42{\scriptsize$\pm$0.81} & \textbf{0.07}{\scriptsize$\pm$0.15} & \textbf{0.09}{\scriptsize$\pm$0.13} & 15.48{\scriptsize$\pm$0.23} \\
        \hline
        \hline
        Method & Backbone & Digital Persona & Green Bit & Biometrika & \multicolumn{2}{c|}{Average (8 datasets)} \\
        \hline
        ResNet-FT~\cite{He_2016_CVPR} & ResNet-18 & 9.64{\scriptsize$\pm$2.34} & 44.60{\scriptsize$\pm$13.17} & 16.15{\scriptsize$\pm$6.55} & \multicolumn{2}{c|}{28.27} \\
        Siamese-FT~\cite{Siamese1993} & ResNet-18 & 15.63{\scriptsize$\pm$5.94} & 5.94{\scriptsize$\pm$3.89} & 5.24{\scriptsize$\pm$1.17} & \multicolumn{2}{c|}{18.08} \\
        \hline
        CLIP-linear~\cite{CLIP} & ViT-B/32 & 4.29{\scriptsize$\pm$0.23} & 6.35{\scriptsize$\pm$0.71} & 9.97{\scriptsize$\pm$0.43} & \multicolumn{2}{c|}{15.95} \\
        CoOp~\cite{zhou2022coop} & ViT-B/32 & 3.73{\scriptsize$\pm$0.44} & 5.77{\scriptsize$\pm$0.50} & 10.48{\scriptsize$\pm$1.18} & \multicolumn{2}{c|}{16.08} \\
        Cross-Modal~\cite{Lin_2023_CVPR} & ViT-B/32 & 2.91{\scriptsize$\pm$0.53} & 3.37{\scriptsize$\pm$0.58} & 13.71{\scriptsize$\pm$1.13} & \multicolumn{2}{c|}{17.31} \\
        \hline
        PaDiM~\cite{padim} & ResNet-18 & 35.16{\scriptsize$\pm$1.10} & 13.16{\scriptsize$\pm$0.99} & 19.41{\scriptsize$\pm$1.34} & \multicolumn{2}{c|}{21.18} \\
        RegAD~\cite{regad} & ResNet-18 & 29.32{\scriptsize$\pm$1.03} & 19.06{\scriptsize$\pm$0.00} & 18.36{\scriptsize$\pm$2.01} & \multicolumn{2}{c|}{20.76} \\
        MambaAD~\cite{he2024mambaad} & MambaAD & 10.73{\scriptsize$\pm$1.10} & 2.90{\scriptsize$\pm$0.63} & 6.76{\scriptsize$\pm$0.52} & \multicolumn{2}{c|}{20.87} \\
        Bayes-PFL~\cite{Qu_2025_CVPR} & ViT-L/14-336 & 4.20{\scriptsize$\pm$0.36} & 1.08{\scriptsize$\pm$0.61} & 2.87{\scriptsize$\pm$0.67} & \multicolumn{2}{c|}{9.70} \\
        InvAD~\cite{InvAD} & Wide-ResNet-50 & 17.40{\scriptsize$\pm$1.05} & 3.93{\scriptsize$\pm$0.67} & 9.22{\scriptsize$\pm$1.09} & \multicolumn{2}{c|}{29.95} \\
        SubspaceAD~\cite{Lendering_2026_CVPR} & DINOv2 ViT-L/14 & 6.63{\scriptsize$\pm$0.47} & 2.29{\scriptsize$\pm$0.55} & 1.90{\scriptsize$\pm$0.34} & \multicolumn{2}{c|}{21.52} \\
        AnomalyVFM~\cite{Fucka_2026_CVPR} & DINOv2 ViT-L/14 & \textbf{0.63}{\scriptsize$\pm$0.45} & 1.11{\scriptsize$\pm$0.23} & 3.43{\scriptsize$\pm$1.88} & \multicolumn{2}{c|}{8.10} \\
        \hline
        \multirow{4}{*}{PLAID} & ResNet-18 & 12.87{\scriptsize$\pm$0.77} & 1.21{\scriptsize$\pm$0.36} & 15.29{\scriptsize$\pm$0.74} & \multicolumn{2}{c|}{7.24} \\
          & ResNet-152 & 9.81{\scriptsize$\pm$0.35} & \underline{0.43}{\scriptsize$\pm$0.00} & 10.15{\scriptsize$\pm$0.60} & \multicolumn{2}{c|}{5.54} \\
          & ViT-base & \underline{1.73}{\scriptsize$\pm$0.26} & \textbf{0.00}{\scriptsize$\pm$0.00} & \textbf{1.20}{\scriptsize$\pm$0.00} & \multicolumn{2}{c|}{\underline{4.53}} \\
          & DINOv2 ViT-L/14 & 3.05{\scriptsize$\pm$0.47} & \textbf{0.00}{\scriptsize$\pm$0.00} & \underline{1.40}{\scriptsize$\pm$0.19} & \multicolumn{2}{c|}{\textbf{3.51}} \\
        \hline
    \end{tabular}}
\end{table*}

{
\textbf{Equal error rate.} Table~\ref{tab:eer} compares the EER of PLAID with those of the 12 baselines. PLAID obtains average EERs of 7.24\%, 5.54\%, 4.53\%, and 3.51\% with ResNet-18, ResNet-152, ViT-base, and DINOv2 ViT-L/14, respectively, while the lowest average EER of the baselines is 8.10\% (AnomalyVFM). With DINOv2 ViT-L/14, PLAID obtains a lower EER than all 12 baselines on six of the eight datasets, and an EER below 2\% on five of the eight datasets.
}

\begin{table*}[!t]
    \centering
    \caption{Wilcoxon signed-rank test of PLAID vs.\ the 12 baselines in Table~\ref{tab:AUROC_comparison_signature} with the 371 test identities of the 8 datasets as paired observations. One-sided test (PLAID has a higher AUROC or a lower EER than the baseline). The AUROC and EER of each identity are averaged over the 5 runs. All comparisons are significant at $\alpha=0.05$ after Holm correction over the 24 comparisons of each backbone. ``DINOv2'' denotes DINOv2 ViT-L/14.}
    \label{tab:wilcoxon_identity}
    \fitwidth{
    \begin{tabular}{|l|cccc|cccc|}
        \hline
        \multirow{2}{*}{Baseline} & \multicolumn{4}{c|}{AUROC} & \multicolumn{4}{c|}{EER} \\
        \cline{2-9}
         & ResNet-18 & ResNet-152 & ViT-base & DINOv2 & ResNet-18 & ResNet-152 & ViT-base & DINOv2 \\
        \hline
        ResNet-FT~\cite{He_2016_CVPR} & $2.2{\times}10^{-57}$ & $6.1{\times}10^{-59}$ & $6.1{\times}10^{-60}$ & $7.8{\times}10^{-61}$ & $1.0{\times}10^{-55}$ & $3.0{\times}10^{-58}$ & $2.3{\times}10^{-59}$ & $1.7{\times}10^{-60}$ \\
        Siamese-FT~\cite{Siamese1993} & $3.5{\times}10^{-50}$ & $2.4{\times}10^{-53}$ & $2.5{\times}10^{-55}$ & $1.6{\times}10^{-57}$ & $1.6{\times}10^{-46}$ & $3.8{\times}10^{-51}$ & $1.7{\times}10^{-54}$ & $1.3{\times}10^{-56}$ \\
        \hline
        CLIP-linear~\cite{CLIP} & $3.3{\times}10^{-40}$ & $1.6{\times}10^{-45}$ & $5.9{\times}10^{-41}$ & $1.5{\times}10^{-48}$ & $1.0{\times}10^{-35}$ & $1.7{\times}10^{-42}$ & $9.1{\times}10^{-39}$ & $1.7{\times}10^{-46}$ \\
        CoOp~\cite{zhou2022coop} & $2.3{\times}10^{-42}$ & $1.5{\times}10^{-47}$ & $5.1{\times}10^{-44}$ & $3.0{\times}10^{-50}$ & $8.5{\times}10^{-38}$ & $1.9{\times}10^{-44}$ & $9.3{\times}10^{-42}$ & $4.1{\times}10^{-48}$ \\
        Cross-Modal~\cite{Lin_2023_CVPR} & $2.6{\times}10^{-44}$ & $4.1{\times}10^{-48}$ & $5.1{\times}10^{-45}$ & $7.0{\times}10^{-51}$ & $1.8{\times}10^{-40}$ & $2.1{\times}10^{-45}$ & $5.7{\times}10^{-44}$ & $1.4{\times}10^{-49}$ \\
        \hline
        PaDiM~\cite{padim} & $2.3{\times}10^{-52}$ & $1.9{\times}10^{-55}$ & $4.3{\times}10^{-35}$ & $1.5{\times}10^{-46}$ & $4.8{\times}10^{-49}$ & $5.1{\times}10^{-54}$ & $1.4{\times}10^{-35}$ & $1.7{\times}10^{-46}$ \\
        RegAD~\cite{regad} & $5.2{\times}10^{-47}$ & $2.6{\times}10^{-51}$ & $1.6{\times}10^{-26}$ & $2.8{\times}10^{-41}$ & $2.0{\times}10^{-43}$ & $2.6{\times}10^{-49}$ & $1.1{\times}10^{-27}$ & $7.7{\times}10^{-42}$ \\
        MambaAD~\cite{he2024mambaad} & $1.7{\times}10^{-49}$ & $4.4{\times}10^{-52}$ & $1.9{\times}10^{-54}$ & $2.9{\times}10^{-55}$ & $1.2{\times}10^{-47}$ & $6.1{\times}10^{-51}$ & $6.3{\times}10^{-54}$ & $1.1{\times}10^{-54}$ \\
        Bayes-PFL~\cite{Qu_2025_CVPR} & $4.1{\times}10^{-31}$ & $2.3{\times}10^{-37}$ & $3.2{\times}10^{-32}$ & $2.4{\times}10^{-41}$ & $1.0{\times}10^{-27}$ & $4.6{\times}10^{-35}$ & $1.8{\times}10^{-32}$ & $1.4{\times}10^{-40}$ \\
        InvAD~\cite{InvAD} & $3.6{\times}10^{-53}$ & $7.9{\times}10^{-55}$ & $1.0{\times}10^{-55}$ & $3.1{\times}10^{-56}$ & $3.5{\times}10^{-51}$ & $2.5{\times}10^{-53}$ & $2.3{\times}10^{-55}$ & $8.5{\times}10^{-56}$ \\
        SubspaceAD~\cite{Lendering_2026_CVPR} & $1.2{\times}10^{-47}$ & $6.9{\times}10^{-50}$ & $2.6{\times}10^{-51}$ & $4.5{\times}10^{-52}$ & $2.4{\times}10^{-43}$ & $7.8{\times}10^{-47}$ & $1.1{\times}10^{-50}$ & $2.1{\times}10^{-51}$ \\
        AnomalyVFM~\cite{Fucka_2026_CVPR} & $1.4{\times}10^{-32}$ & $6.1{\times}10^{-37}$ & $3.7{\times}10^{-36}$ & $4.5{\times}10^{-42}$ & $2.4{\times}10^{-26}$ & $1.8{\times}10^{-32}$ & $1.8{\times}10^{-31}$ & $2.2{\times}10^{-38}$ \\
        \hline
    \end{tabular}}
\end{table*}

\textbf{Wilcoxon signed-rank test analysis.}
{
We perform a one-sided Wilcoxon signed-rank test~\cite{demsar2006statistical} to verify that PLAID's gains are statistically significant, using the 371 test identities of the 8 datasets as paired observations and the AUROC and EER of each identity averaged over the 5 runs. As shown in Table~\ref{tab:wilcoxon_identity}, PLAID obtains a significantly higher AUROC and a significantly lower EER than each of the 12 baselines in Table~\ref{tab:AUROC_comparison_signature} with all four backbones (all $p<10^{-25}$), and all comparisons remain significant after Holm correction over the 24 comparisons of each backbone. For example, with the same DINOv2 ViT-L/14 backbone, PLAID obtains a higher AUROC than AnomalyVFM on 253 identities and a lower AUROC on 25 identities, and the two are equal on the other 93 identities.
}

\begin{table}[!t]
    \centering
    \caption{Comparisons of time for training, modeling, and verification phases (seconds), and number of parameters. The ``–’’ indicates the method does not have the corresponding phase. }
    \fitwidth{$
    \begin{tabular}{|c|c|cccc|}
        \hline
         \multirow{1}{*}{Method} & \multirow{1}{*}{Backbone} & Training&Modeling&Verification&\# Parameters \\
        \hline
        ResNet-FT~\cite{He_2016_CVPR} & ResNet-18  &  1752.38s &  -  &  \textbf{0.022}s & 3.05M  \\
        CoOp~\cite{zhou2022coop} & ViT-B/32 &  1718.20s &  -  & \underline{0.025}s & \textbf{8.19K}   \\
        RegAD~\cite{regad}& ResNet-18 &  1529.78s &  \textbf{0.43}s   & 0.230s & 5.32M  \\
        \hline
        \multirow{2}{*}{PLAID} & ResNet-18 &  - &  \underline{2.07}s  &  0.062s& \underline{0.09M}   \\
           & ResNet-152  &  - &  {3.16}s & 0.094s&  0.35M  \\
        \hline
    \end{tabular}
    $}
    \label{tab:time_parameters}
\end{table}

\textbf{Training and parameter efficiency.}
Table~\ref{tab:time_parameters} shows the time taken for training, modeling, and inference phases as well as the number of parameters for each method on the Green Bit dataset (8-shot setting).
For comparison, we report three representative baselines (fine-tuning-based, CLIP-based, and anomaly-detection-based) to cover major method families while keeping the table concise and readable. We use Green Bit as a benchmark because runtime is primarily governed by input resolution and tensor size.
The training time is measured across the entire Green Bit dataset, while the modeling phase time is recorded per identity. For the verification phase, we report the inference time for a single image. The running times are measured on an NVIDIA GeForce RTX 3090 GPU (24GB).
The total parameter calculation of our method is: $u \times v \times c + u \times v $.
Our method requires only about 2 seconds for modeling each identity, with a total parameter count of just 0.09M. For comparison, we selected one representative method from each of the three paradigms. We found that models requiring training typically demand significantly more time.
Even anomaly detection-based methods, such as RegAD~\cite{regad} (using PaDiM~\cite{padim}), require considerable time for pre-training. Notably, even when using a larger network backbone, our method takes only around 3.16 seconds and 0.35M parameters to model an identity, highlighting its scalability.
This efficiency makes our approach particularly well-suited for large-scale systems with a large number of users.

We believe that there are three reasons for the better recognition performance of our method. First, PLAID constructs a multivariate Gaussian model for each patch, effectively capturing subtle spatial variations at each position (positions are modeled independently).
Second, by explicitly modeling both positive and negative class distributions for each identity, PLAID enables identity-specific intra-class and inter-class alignment.
Third, the integration of patch-based inference with Gaussian-driven subspace learning allows PLAID to efficiently adapt to diverse biometric verification tasks.
Furthermore, its reliance on pre-trained DNNs' features ensures computational efficiency and scalability, even in data-scarce scenarios.

\section{Conclusion}
In this paper, we introduced PLAID, a novel method for few-shot image biometric verification that integrates patch-level Gaussian modeling with discriminative subspace learning. By leveraging localized embeddings and {statistical} modeling, PLAID {enhances} feature discrimination, effectively maximizing inter-class separability while minimizing intra-class variance. Moreover, its patch-based architecture is well-suited for fine-grained verification tasks.
Extensive experiments across multiple biometric datasets demonstrate {PLAID's} robustness and effectiveness, showcasing its versatility across various network backbones. PLAID remains effective without forgeries of the enrolled identity, and against random impostors, it obtains a higher average AUROC and a lower average EER than all compared methods. By effectively identifying sophisticated forgeries and presentation attacks from minimal samples, our approach strengthens the security and reliability of biometric authentication systems in practical applications.

\textbf{Limitations and future work.}
Despite its significant advantages, PLAID has certain limitations.
First, its performance is heavily dependent on pre-trained DNNs' features, which may inherit biases from the pre-training datasets. Incorporating more robust backbone networks or fine-tuning strategies tailored to specific domains could further enhance its effectiveness.
Second, while PLAID performs well across different backbones, its efficiency may be impacted when handling extremely high-dimensional activation vectors. {Exploring advanced dimensionality reduction techniques could improve} computational efficiency without sacrificing performance.

In future work, we aim to extend PLAID to multimodal verification tasks by integrating audio or text modalities, {broadening} its applicability to more diverse verification scenarios. This expansion would further enhance PLAID’s flexibility and effectiveness in addressing a broader range of real-world challenges.

\bibliographystyle{ieeetr}
\bibliography{main}

\end{document}